\documentclass[letterpaper]{article} %
\usepackage[ccby]{aaai2027}  %
\usepackage[hyphens]{url}  %
\usepackage{graphicx} %
\usepackage{natbib}  %
\usepackage{caption} %
\usepackage{algorithm}
\usepackage{algorithmic}
\usepackage{booktabs}
\usepackage{amsmath,amssymb,amsfonts,bm}

\newcommand{\Mg}{M_\gamma}
\newcommand{\Wabs}{W}                                   %
\newcommand{\Wh}{\widehat{W}}
\newcommand{\Mpre}{M^{\mathrm{pre}}}                   %
\newcommand{\Mhpre}{\widehat M^{\mathrm{pre}}}         %
\newcommand{\dgoal}{\delta_g}
\newcommand{\hit}{\tau}                                 %
\newcommand{\gp}{\gamma'}
\newcommand{\E}{\mathbb{E}}
\newcommand{\PP}{\mathbb{P}}

\title{Goal-Conditioned Successor-Measure Estimation via \\ Absorbing-Atom Factorization}
\author{
    JeHwan Ryu\textsuperscript{\rm 1},
    Minsu Lee\textsuperscript{\rm 2}\thanks{Corresponding authors.},
    Byoung-Tak Zhang\textsuperscript{\rm 1,\rm 3}\footnotemark[1]
}
\affiliations{
    \textsuperscript{\rm 1}Interdisciplinary Program in Neuroscience, Seoul National University\\
    \textsuperscript{\rm 2}Department of AI Convergence, Sungshin Women's University\\
    \textsuperscript{\rm 3}Department of Computer Science and Engineering, Seoul National University\\
    \{jhryu, btzhang\}@bi.snu.ac.kr, mslee@sungshin.ac.kr
}

\begin{document}
\maketitle

\begin{abstract}
Goal-conditioned successor measures represent discounted future visitation for long-horizon goal-reaching.
Under goal absorption, they decompose into an atomic component at the goal and a pre-absorption component.
A single generative estimator, however, does not fully reflect this structure, since one model must
jointly represent the goal-atom mass and the pre-absorption distribution. We propose \emph{Absorbing-Atom Factorization} (AAF), which separately estimates the scalar
goal-atom mass and learns the normalized pre-absorption measure with a survival-corrected target. This
correction can attenuate long-range bootstrap error propagation when the goal carries appreciable discounted
mass while exactly preserving the requested successor measure. Controlled diagnostics identify inaccurate
implicit goal-atom mass estimation as a major source of high-discount error and show that AAF also improves the
pre-absorption component. Evaluations under learned policies show lower goal-atom and pre-absorption errors
across multiple tasks. Downstream evaluations show improved goal selection and lower error in subgoal composition
over longer goal distances.
\end{abstract}

\section{Introduction}
\label{sec:intro}

Successor measures summarize a policy's discounted future visitation as a conditional distribution over
states \citep{DAYAN,SR,FB}. Because state-based returns are linear functionals of this distribution, a learned
successor measure enables zero-shot policy evaluation for new state-based rewards under a fixed policy. To
model the full distribution in continuous state spaces, a common approach is to parameterize the successor
measure with a generative model, enabling direct sampling of long-horizon future states without sequential
rollouts at inference \citep{GAMMAMODELS,TDFLOW}. Such models can exploit the Bellman recursion for
temporal-difference (TD) training, propagating long-horizon information through local transitions, even from
data collected under another policy.
The learned distribution is indexed by the successor-measure discount, which defines a geometric prediction
horizon: a larger discount shifts probability mass toward states visited later in the trajectory.

In goal-conditioned problems, the specified goal $g$ fixes the policy and therefore its future
visitation, so conditioning the successor measure on $g$ lets a single predictor cover every goal. For example,
a delivery drone can compare its candidate drop points by each route's ground risk, under a risk map that changes
hourly. A goal-reaching value reflects when the drone arrives but not where it is exposed to risk, and a risk
value learned for one map is stale once the map changes. The predicted visitation, by contrast, can simply be
rescored. At a given discount, however, all state--goal pairs are predicted over one geometric horizon, although they
actually reach the goal at widely different times. A small discount leaves the
prediction for distant pairs almost uninformative about visitation near the goal; a large discount overshoots
the hitting times of pairs that arrive much sooner.

Under goal absorption, all visitation after goal achievement accumulates at a single absorbing goal state, concentrating mass on its singleton---the
\emph{goal atom}. The successor measure therefore decomposes into an atomic component carrying the
\emph{goal-atom mass} and a \emph{pre-absorption component}. For short-hitting pairs, that mass can account
for a large share of the target.

A natural approach to estimating this measure is a single goal-conditioned generative model for both
components; we call it a \emph{direct successor-measure (SM) estimator}. Under goal absorption, however, it faces two distinct
but coupled estimation problems.
The first is representational: one generator must realize a singular goal atom together with a
separate pre-absorption distribution, making atom error consequential when the goal carries much of the
measure. The second concerns bootstrapping: TD training propagates the pre-absorption component through the
recursion for the entire successor measure, whose horizon can remain longer than the goal-hitting scale
requires.

\begin{figure}[!t]\centering
\includegraphics[width=0.98\columnwidth]{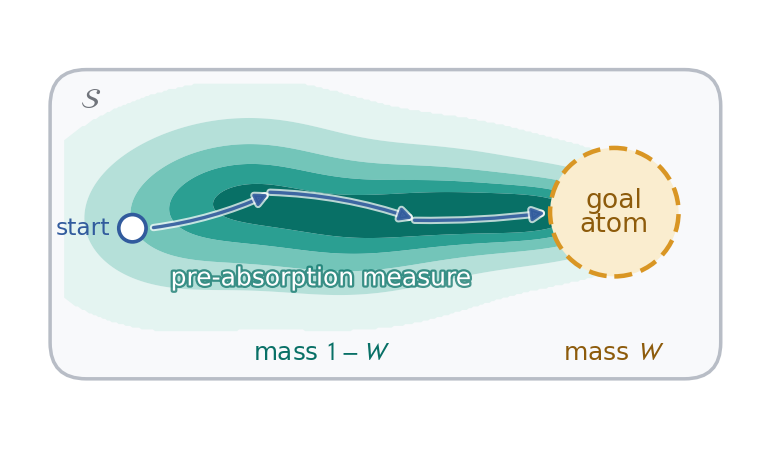}
\caption{AAF decomposes the goal-conditioned successor measure into a normalized pre-absorption measure
(teal; mass $1-\Wabs$) and an atomic component at the goal (orange; mass $\Wabs$). It estimates the two
components separately and recombines them.}
\label{fig:concept}
\end{figure}

We address these problems with \emph{Absorbing-Atom Factorization} (AAF), which exactly decomposes the
successor measure into goal and pre-absorption components (Figure~\ref{fig:concept}). AAF separates how much
discounted visitation accumulates at the goal from how it is distributed beforehand: a scalar estimator
captures the former, while a generative model learns the latter with a survival-corrected target whose bootstrap
horizon shortens as the goal-atom mass grows. The two estimates recombine exactly at the requested discount.

In continuous PointMaze under a scripted target policy, matched comparisons identify inaccurate implicit
goal-atom mass as a major source of high-discount error and show that AAF also improves the pre-absorption
component. Under learned target policies across four tasks, AAF's TD goal-mass estimator has lower error than
the absorbing direct SM estimator in every task and at every tested discount. In downstream PointMaze tasks, AAF improves
goal selection and, given an on-path subgoal, yields more accurate composition over longer distances.

\paragraph{Contributions.}
\begin{itemize}\itemsep2pt
  \item We distinguish implicit goal-atom error from pre-absorption error in direct SM estimation and
  identify goal-atom under-allocation as a major source of high-discount error.
  \item We propose AAF, which estimates the goal-atom mass separately and learns the normalized
  pre-absorption measure with a survival-corrected target; their recombination exactly preserves the
  requested successor measure.
  \item We verify in controlled diagnostics that AAF addresses both error sources and show that its gains
  persist across four tasks under learned target policies and that it improves downstream tasks.
\end{itemize}
\section{Preliminaries}
\label{sec:prelim}

\paragraph{Absorbing goal-conditioned MDP.}
We model the environment as a reward-free discounted MDP
$\mathcal M=(\mathcal S,\mathcal A,P,\gamma)$. Here, $\mathcal S$ and $\mathcal A$ denote the state and
action spaces, $P:\mathcal S\times\mathcal A\to\mathcal P(\mathcal S)$ is the transition kernel, and
$\gamma\in[0,1)$ is the discount factor. A goal descriptor $g$ specifies an achievement region $G_g\subseteq\mathcal S$, and the
target-policy family is denoted by $\pi(a\mid s,g)$. For a fixed goal, we write
$\pi_g(a\mid s):=\pi(a\mid s,g)$. Starting from $S_0=s$ and $A_0=a$, the process evolves according to
$S_{t+1}\sim P(\cdot\mid S_t,A_t)$ and $A_{t+1}\sim\pi_g(\cdot\mid S_{t+1})$.

For goal reaching, let $\hit=\inf\{t\ge 0:S_t\in G_g\}$ be the first hitting time in the original process.
We use the standard absorbing augmentation: upon first entering $G_g$, all states in the region are represented
by a single state $g$, and the process remains at $g$ thereafter. We reuse $S_t$ and $P$ for the augmented
process when no ambiguity arises. This construction does not require the target policy to reach the goal almost
surely; we set $\gamma^\infty=0$ for trajectories that never reach it.

\paragraph{Successor measure.}
For a fixed goal $g$ and an initial state--action pair $(s,a)$, the normalized successor measure of the fixed
policy $\pi_g$ is
\begin{equation}
  \Mg^{\pi_g}(\cdot\mid s,a)
  =(1-\gamma)\sum_{t\ge0}\gamma^{t}
  \PP(S_t\in\cdot\mid s,a,\pi_g).
  \label{eq:occ}
\end{equation}
This probability measure, a normalized discounted state-occupancy measure indexed by $(s,a)$, describes the
policy's discounted state visitation \citep{DAYAN,SR}. Equivalently,
if $T\sim\operatorname{Geom}(1-\gamma)$ is independent of the trajectory, with
$\PP(T=t)=(1-\gamma)\gamma^t$, then $\Mg^{\pi_g}$ is the law of $S_T$. We adopt the current-state convention:
the term at $t=0$ places mass $1-\gamma$ at $s$. Under this convention, a state-based discounted return can
be written as
\[
  Q_{\gamma,r}^{\pi_g}(s,a)
  =\frac{1}{1-\gamma}
  \int r(x)\,\Mg^{\pi_g}(dx\mid s,a).
\]

To represent this family with a single estimator shared across goals, we make its goal dependence explicit
and write $\Mg^{\pi}(\cdot\mid s,a,g)\equiv\Mg^{\pi_g}(\cdot\mid s,a)$. Under the absorbing augmentation,
all observations at and after $\hit$ are represented by $g$. Formally, the goal atom is the absorbing
singleton $\{g\}$, and $\dgoal$ denotes the Dirac measure supported at $g$; observations before $\hit$ form
the remaining non-goal component.

\paragraph{Geometric horizon models.}
A geometric horizon model (GHM, or $\gamma$-model) represents the successor measure of a fixed policy with a
conditional generative model \citep{GAMMAMODELS,THAKOOR}. In our setting, a single model also conditions on
$g$ to represent the family $\Mg^{\pi}(\cdot\mid s,a,g)$. This measure can be learned from one-step transitions
by temporal-difference bootstrapping because it is the fixed point of the Bellman recursion
\begin{equation}
\begin{aligned}
  \Mg^{\pi}(\cdot\mid s,a,g)
  &=(1-\gamma)\delta_s\\
  &\quad+\gamma\,\E_{\substack{s'\sim P(\cdot\mid s,a)\\a'\sim\pi(\cdot\mid s',g)}}
  \left[\Mg^{\pi}(\cdot\mid s',a',g)\right].
\end{aligned}
  \label{eq:sm-bellman}
\end{equation}
Under our current-state convention, this recursion yields a TD target that selects the current state with
probability $1-\gamma$ and otherwise bootstraps a successor sample from the next state. Flow matching
\citep{LIPMAN} is one way to fit this normalized measure target, but the recursion is agnostic to the choice
of measure learner \citep{TDFLOW,INFOM,ORS}.
\section{Method}
\label{sec:method}

AAF separates a successor measure into two estimation problems: a scalar discounted hitting mass and a
distribution conditioned on not yet reaching the goal. The split preserves the original successor-measure discount while
inducing a state--goal-dependent pre-absorption bootstrap coefficient for the second problem. Algorithm~\ref{alg:factored}
summarizes training.

\subsection{Absorbing-atom factorization}
\label{sec:factorization}

Fix $(s,a,g)$ and let $T\sim\operatorname{Geom}(1-\gamma)$ be independent of the trajectory. Since the
successor measure is the law of $S_T$, we partition this law according to whether the geometric clock stops
before or after goal hitting:
\[
\begin{aligned}
  \Mg^{\pi}(\cdot\mid s,a,g)
  &=\PP(S_T\in\cdot,T<\hit\mid s,a,\pi,g)\\
  &\quad+\PP(S_T\in\cdot,\hit\le T\mid s,a,\pi,g).
\end{aligned}
\]
On the event $\{\hit\le T\}$, the absorbing augmentation gives $S_T=g$. We define the mass of this event as
\[
  W_\gamma^\pi(s,a,g)
  :=\PP(\hit\le T\mid s,a,\pi,g).
\]
We write this quantity as $\Wabs$ when its arguments are clear. Since $T$ is independent of the trajectory
and $\PP(T\ge t)=\gamma^t$, marginalizing over $T$ gives
\begin{equation}
  \Wabs
  =\E_{P,\pi}\!\left[\gamma^{\hit}\mid s,a,g\right].
\label{eq:wabs}
\end{equation}
Equivalently, $\Wabs$ is the probability of reaching the goal before the independent geometric horizon
ends---a discounted notion of reachability used in first-occupancy and subgoal models \citep{FR,GSP}.
It is large when the target policy reaches the goal well within the geometric horizon and small when it
rarely does.

The complementary event has mass $\PP(T<\hit\mid s,a,\pi,g)=1-\Wabs$. When $\Wabs<1$, normalizing its
submeasure defines the pre-absorption successor measure
\begin{equation}
\begin{aligned}
  \Mpre(\cdot\mid s,a,g)
  &:=\frac{\PP(S_T\in\cdot,T<\hit\mid s,a,\pi,g)}{1-\Wabs}\\
  &=\PP(S_T\in\cdot\mid T<\hit,s,a,\pi,g).
\end{aligned}
\label{eq:preabs}
\end{equation}
We suppress the dependence of $\Wabs$ and $\Mpre$ on $\gamma$ and $\pi$ when it is clear from
context.

Substituting these two conditional components into the event partition yields the exact decomposition
\begin{equation}
  \Mg^{\pi}(\cdot\mid s,a,g)
  =(1-\Wabs)\Mpre(\cdot\mid s,a,g)+\Wabs\dgoal.
  \label{eq:factor}
\end{equation}

The atomic component $\Wabs\dgoal$ and the unnormalized pre-absorption component
$(1-\Wabs)\Mpre$ have total masses $\Wabs$ and $1-\Wabs$, respectively; $\dgoal$ and $\Mpre$ themselves
each have unit mass. For $s\notin G_g$, $\hit\ge1$, so $\Wabs\le\gamma<1$. For $s\in G_g$, $\hit=0$,
$\Wabs=1$, and $\Mg^{\pi}=\dgoal$; no pre-absorption distribution is required.

The decomposition changes the target assigned to the measure estimator. A direct successor-measure estimator
represents the atomic component at the goal and the pre-absorption component jointly in a single estimated measure. AAF instead
estimates the goal-atom mass with a bounded scalar estimator and uses a separate estimator for $\Mpre$. This
makes atom-mass estimation an explicit scalar regression problem rather than an implicit property of a learned
measure.

\subsection{Pre-absorption recursion and its horizon}
\label{sec:adaptive-horizon}

The normalized pre-absorption measure also satisfies a one-step recursion with a state--goal-dependent
bootstrap coefficient. For compactness, write $z=(s,a,g)$ and let $z'=(s',a',g)$ follow
$P_\pi(\cdot\mid z)$. A one-step decomposition gives a recursion for the corresponding unnormalized submeasure.
Normalizing this recursion by its total mass $1-\Wabs(z)$ and using the first-step relation
$\Wabs(z)=\gamma\E_{z'}[\Wabs(z')]$ yields
\begin{equation}
\begin{aligned}
  \Mpre(z)&=(1-\gp(z))\delta_s
  +\gp(z)\,\E_{z'\sim\widetilde P_\pi(\cdot\mid z)}[\Mpre(z')],\\
  \gp(z)&=\frac{\gamma-\Wabs(z)}{1-\Wabs(z)}.
\end{aligned}
  \label{eq:adaptivegamma}
\end{equation}

where $\widetilde P_\pi$ is the next-state kernel obtained by reweighting $P_\pi$ in proportion to the
remaining pre-absorption mass $1-\Wabs(z')$, thereby excluding transitions into the goal.

We interpret $\gp$ as the discount of this recursion and hence its horizon. Since
$0\le\Wabs\le\gamma$, we have $0\le\gp\le\gamma$, and $\gp$ decreases monotonically with $\Wabs$. When
$\Wabs(z)\approx0$, the horizon remains essentially unchanged; appreciable goal mass instead shortens it.
For a deterministic hitting time $d$, $\Wabs=\gamma^d$ and $\gp\to(d-1)/d$ as $\gamma\to1$, so the
pre-absorption horizon remains on the goal-hitting scale even as the original geometric horizon diverges.

This coefficient is not a separate design choice, since the exact recursion fixes it, nor a standalone
replacement for $\gamma$: normalization also changes the next-state kernel to
$\widetilde P_\pi$, and both changes are needed for the exact recursion in stochastic dynamics. Recombining
$\Mpre$ with the goal atom through Equation~\eqref{eq:factor} preserves the successor measure at the requested
discount $\gamma$. Appendices~\ref{supp:preabs-change} and~\ref{supp:spectral} give the full change-of-measure derivation and a tabular conditioning analysis.

\subsection{Estimating the two factors}
\label{sec:estimator}

\paragraph{Goal-atom mass.}
AAF accommodates different estimators of the goal-atom mass $\Wabs$ and does not prescribe how it is obtained.
For a declared target policy $\pi$, a general choice is scalar TD, with the boundary value
$\Wabs^\pi(s,a,g)=1$ for $s\in G_g$ and the following first-step recursion for $s\notin G_g$:
\begin{equation}
\begin{aligned}
  \Wabs^{\pi}(s,a,g)
  &=\gamma\,\E_{s'\sim P(\cdot\mid s,a)}\!\left[
    \mathbf 1[s'\in G_g]\right.\\[-2pt]
  &\left.\qquad
    +\mathbf 1[s'\notin G_g]
    \E_{a'\sim\pi(\cdot\mid s',g)}
    [\Wabs^{\pi}(s',a',g)]
  \right].
\end{aligned}
  \label{eq:wbellman}
\end{equation}
This is the action-value recursion for a unit payoff received at first goal hitting and discounted by
$\gamma^{\hit}$, extending the first-occupancy recursion to action values, goal regions, and
goal-conditioned target policies \citep{FR}. We fit a bounded estimator $\widehat W\in[0,1]$ to it.

In deterministic reaching problems, $\Wabs$ can instead be obtained from a goal distance. If
$d^\pi(s,a,g)$ is the deterministic remaining hitting time under $\pi$, then
$W^\pi(s,a,g)=\gamma^{d^\pi(s,a,g)}$. In particular, under deterministic dynamics and an optimal reaching
policy, a learned shortest-path or quasimetric distance $d^*$ provides $W^*=\gamma^{d^*}$
\citep{QRL,TMD}. Under stochastic reaching this relation is generally insufficient, because $W=\E[\gamma^{\hit}]$ depends on
the full hitting-time distribution.

\paragraph{Pre-absorption measure.}
Conditioning on survival changes the mass of the bootstrap component: each next state should contribute in
proportion to the pre-absorption mass it still carries. For a non-goal conditioning tuple
$z=(s,a,g)$ with $s\notin G_g$, consider a transition $(s,a,s')$, let
$a'\sim\pi(\cdot\mid s',g)$, and define the remaining pre-absorption mass at $z'=(s',a',g)$ as
\begin{equation}
  m'=\mathbf 1[s'\notin G_g]\bigl[1-\Wabs(s',a',g)\bigr].
  \label{eq:survivalmass}
\end{equation}
The pre-absorption measure then satisfies the normalized recursion
\begin{equation}
  \Mpre(\cdot\mid z)
  =\frac{(1-\gamma)\delta_s
  +\gamma\E_{z'\sim P_\pi(\cdot\mid z)}[m'\Mpre(\cdot\mid z')]}
  {1-\Wabs(z)}.
  \label{eq:survivaltarget}
\end{equation}
Equation~\eqref{eq:survivaltarget} is Equation~\eqref{eq:adaptivegamma} written under the original kernel
$P_\pi$, with $m'$ providing the survival reweighting that induces $\widetilde P_\pi$.
The weight $m'$ implements this: the indicator removes branches entering the goal, where $\Mpre$ is
undefined, and $1-\Wabs(z')$ is the mass each remaining branch still carries. Without it, every $z'$ would
contribute unit mass, giving the right-hand side of Equation~\eqref{eq:survivaltarget} total mass
$1/(1-\Wabs(z))$; we refer to the normalized right-hand side as the
\emph{survival-corrected bootstrap target}.

\subsection{Training and composition}

\begin{algorithm}[H]
\caption{Absorbing-Atom Factorization (AAF) training}
\label{alg:factored}
\small
\begin{algorithmic}[1]
\REQUIRE transitions $\mathcal D_G$, target policy $\pi$, discount $\gamma$
\STATE \textit{Stage 1: goal-atom mass $\widehat W$\ \ (scalar TD)}
\REPEAT
  \STATE sample $(s,a,s',g)\sim\mathcal D_G$,\ \ $a'\sim\pi(\cdot\mid s',g)$
  \STATE $y\gets
    \begin{cases}
      1 & s\in G_g\\
      \gamma & s'\in G_g\\
      \gamma\,\widehat W_{\bar\phi}(s',a',g) & \text{otherwise}
    \end{cases}$
  \STATE gradient step on $\big(\widehat W_\phi(s,a,g)-y\big)^2$
\UNTIL{converged}
\STATE \textit{Stage 2: pre-absorption measure $\Mhpre$\ \ ($\widehat W$ fixed)}
\REPEAT
  \STATE sample $(s,a,s',g)\sim\mathcal D_G,\ s\notin G_g$;\ \ $a'\sim\pi(\cdot\mid s',g)$
  \STATE $m'\gets\mathbf 1[s'\notin G_g]\,(1-\widehat W_\phi(s',a',g))$
  \STATE $\hat s'\sim\Mhpre_{\bar\theta}(\cdot\mid s',a',g)$
  \STATE gradient step on $(1-\gamma)\,\mathcal L_{\mathrm{gen}}(s;z)+\gamma m'\,\mathcal L_{\mathrm{gen}}(\hat s';z)$
\UNTIL{converged}
\RETURN $\widehat M_\gamma=(1-\widehat W_\phi)\,\Mhpre_\theta+\widehat W_\phi\,\delta_g$
\end{algorithmic}
\end{algorithm}

Algorithm~\ref{alg:factored} shows the two stages: AAF trains the scalar goal-atom mass $\widehat W$, then
freezes it and trains a generative model of the pre-absorption measure $\Mhpre$. Each stage reads its
bootstrap target from an exponential-moving-average copy of its own parameters ($\bar\phi$ for $\widehat W$,
$\bar\theta$ for $\Mhpre$; Polyak-updated, Appendix~\ref{supp:flow-implementation}), so the two models are trained iteratively
to solve the recursions in Equations~\eqref{eq:wbellman} and~\eqref{eq:survivaltarget}. AAF can
use any generative model for $\Mhpre$; the survival correction enters only through the two target weights
$1-\gamma$ and $\gamma m'$.

AAF then composes the two learned factors into the successor measure at the requested discount
(Equation~\eqref{eq:factor}): a sample from $\widehat M_\gamma$ is the goal $g$ with probability $\widehat W$
and a pre-absorption state otherwise, and the expected reward splits as
$\int r\,d\widehat M_\gamma=\widehat W\,r(g)+(1-\widehat W)\,\E_{\Mhpre}[r]$, so downstream estimates use the
two factors directly, never forming the joint measure.

\FloatBarrier
\section{Experiments}
\label{sec:experiments}

\begin{figure*}[!t]\centering
\includegraphics[width=\textwidth]{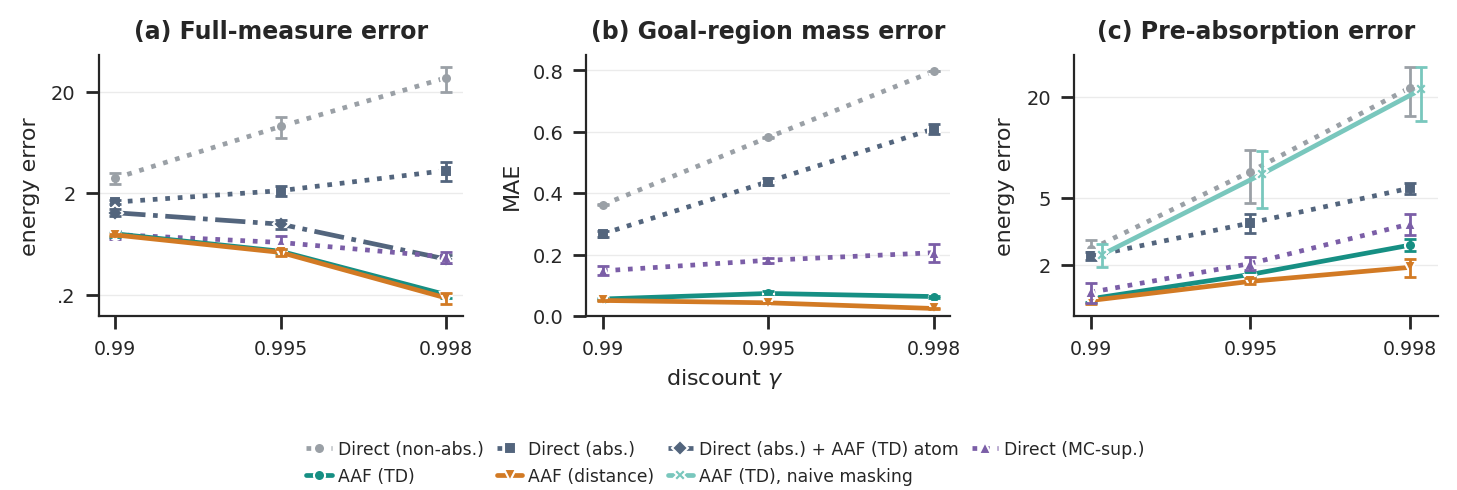}
\caption{Successor-measure error decomposition in controlled PointMaze under a scripted oracle target policy.
Line style denotes estimator structure: dotted for Direct, solid for AAF, and dash-dotted for the hybrid.
The vertical axes of (a) and (c) are logarithmic.
Error bars are $95\%$ $t$-intervals over $n=6$ estimator-training seeds; paired contrasts are given in
Appendix~\ref{supp:crossenv-contrast}.}
\label{fig:ladder}
\end{figure*}

\paragraph{Setting and environments.}
We evaluate four continuous-control tasks: PointMaze-Large, PointMaze-Giant, AntMaze, and Cube, all from
OGBench \citep{OGBENCH} with their public offline datasets. PointMaze-Large is our primary controlled
environment. We estimate the successor measure of a target policy $\pi$ from transitions that may have been
collected by a different data-collection policy.
Training goals follow OGBench's standard current-state/future-state/random mixture, except that the
generative measure estimators in Cube use object goals reached later in the data-collection trajectory to
keep their targets on support. For navigation, whose trajectories are relatively long, we use
$\gamma\in\{.99,.995,.998\}$; for the shorter manipulation task, $\{.9,.95,.99\}$.
Further experimental settings are given in Appendix~\ref{supp:experimental-settings}.

\paragraph{Metrics.}
Following the decomposition, we report the mean absolute error (MAE) of the mass assigned to $G_g$ against its
Monte-Carlo value under goal absorption; for AAF this mass is $\Wh$, and for direct SM estimators it is
measured from generated samples, the rest of which form their pre-absorption measure. We compare predicted and
Monte-Carlo samples of the full measure and of the normalized pre-absorption measure with the parameter-free
energy distance \citep{SZEKELY}. For the non-absorbing variant, goal-region mass is only a reference, as it
does not target the goal-absorbed measure. The MC ground truth uses the same initial action and target-policy
continuation as all estimators, and the direct SM estimator and AAF share one backbone, temporal-difference
conditional flow matching.

\begin{figure*}[t]\centering
\includegraphics[width=0.99\textwidth]{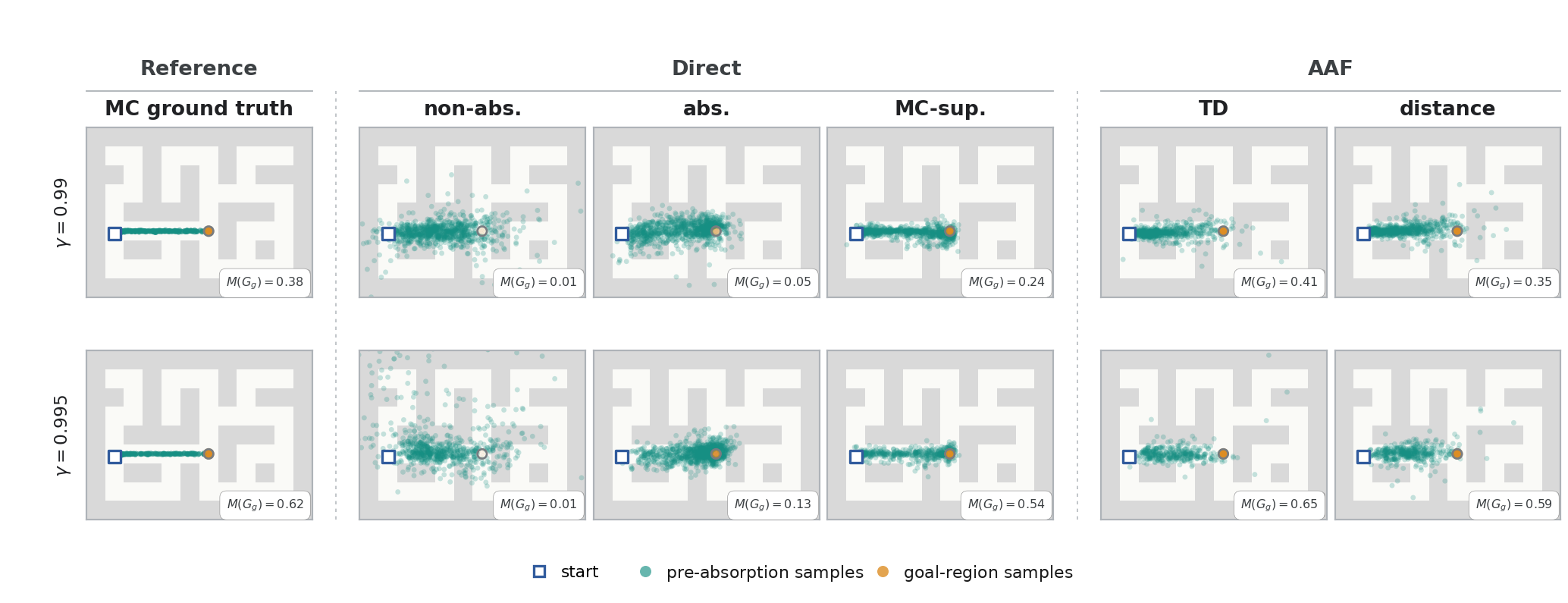}
\caption{Full-measure samples for one fixed PointMaze start--goal pair at $\gamma=.99$ (top) and $.995$ (bottom).
Each panel shows 1,000 equal-mass samples; teal denotes pre-absorption samples, orange denotes goal-region samples,
and the displayed measure's mass $M(G_g)$ inside the goal region is reported at the lower right.}
\label{fig:qualitative}
\end{figure*}

\subsection{Goal absorption in successor-measure estimation}
\label{sec:exp-pm}

\paragraph{Controlled comparison.}
To separate the sources of successor-measure error, we use a scripted oracle target policy in PointMaze and
compare a sequence of estimator variants (Figure~\ref{fig:ladder}). After the first goal hit, a non-absorbing
control continues under the target policy, whereas an absorbing direct SM estimator assigns all subsequent
visitation to the goal. A hybrid replaces the absorbing estimator's goal-region mass with AAF's TD goal-mass
estimate while keeping its goal-excluded distribution, so comparing it with AAF tests whether AAF also improves
the normalized pre-absorption measure once the goal-atom mass is corrected. AAF (distance) is a calibrated
reference variant, with its distance-to-mass mapping fit to Monte-Carlo labels on one half of the evaluation
set and all results reported on the other.

\paragraph{Decomposing high-discount error.}
Imposing goal absorption substantially reduces full-measure error; as the non-absorbing arm targets unmodified
occupancy, this contrast reflects enforcing absorption rather than accuracy on a shared estimand. The absorbing
direct SM estimator nevertheless remains less accurate than AAF, with the gap widening sharply as $\gamma$
increases (Fig.~\ref{fig:ladder}(a)). It realizes only about a quarter of the Monte-Carlo goal-atom mass at each
discount ($0.11/0.15/0.19$ versus $0.38/0.59/0.80$; Fig.~\ref{fig:ladder}(b)), so its goal-atom error grows from
$0.27$ to $0.61$, whereas AAF's TD goal-atom error stays between $0.06$ and $0.07$. Because the goal atom carries
more of the measure at higher $\gamma$, this deficit contributes increasingly to the full-measure gap:
substituting AAF's TD goal-mass estimate accounts for $92\%$ of the error reduction from the absorbing direct SM
estimator to AAF at $\gamma=.998$. Goal-mass correction does not close the gap, however: AAF also has lower
pre-absorption error at every discount (Fig.~\ref{fig:ladder}(c)). Thus, in this controlled study, goal-atom
under-allocation explains a major part of the widening high-discount gap, while improved pre-absorption
estimation provides an additional gain. AAF (distance) attains the lowest goal-atom error on the disjoint test
goals.

\paragraph{Comparison with an MC-supervised direct estimator.}
As a diagnostic, we replace the direct estimator's self-bootstrapped targets with Monte-Carlo targets from
fresh target-policy rollouts, which offline data cannot provide. This reduces all three errors but still
under-allocates goal mass (Fig.~\ref{fig:ladder}(b)), matches AAF in full-measure error only at the lowest
discount, and leaves higher pre-absorption error throughout (Fig.~\ref{fig:ladder}(a,c)). Self-bootstrapping
is therefore not the only source of the direct estimator's high-discount error.

\paragraph{Two uses of the goal-atom estimate.}
AAF uses $\Wh$ twice: in the survival weights of the pre-absorption target and as the goal-atom mass, so its
errors can reach the full measure along two routes. In synthetic tests, moderate bias or noise in $\Wh$ along
the survival route kept pre-absorption error below the direct estimator's in point estimates
(Appendix~\ref{supp:wdose}), but removing the survival correction altogether (naive masking, the
ordinary killed bootstrap) raised it to $1.9$--$8.8$ times AAF's in that experiment, no lower than the direct estimator's in point
estimates (Fig.~\ref{fig:ladder}(c)), consistent with the correction producing the pre-absorption gain. The same
perturbations applied to the goal atom raised full-measure error in most settings, more than along the survival
route. Full-measure accuracy thus depended mainly on the goal-atom estimate itself rather than on its use in the survival weights.

\paragraph{Spatial structure of the estimated measures.}
Figure~\ref{fig:qualitative} illustrates the comparison of Figure~\ref{fig:ladder} for one start--goal pair. As $\gamma$ increases, the ground truth retains corridor-aligned pre-absorption samples while assigning more mass to the goal. The
non-absorbing direct estimator spreads samples broadly; absorption pulls them toward the goal and MC supervision
sharpens the corridor, each raising the goal-region mass, but both absorbing direct estimators still
under-allocate the goal atom. Both AAF variants instead keep
corridor-aligned pre-absorption samples and track the increasing goal mass.

\begin{figure*}[t]\centering
\includegraphics[width=0.99\textwidth]{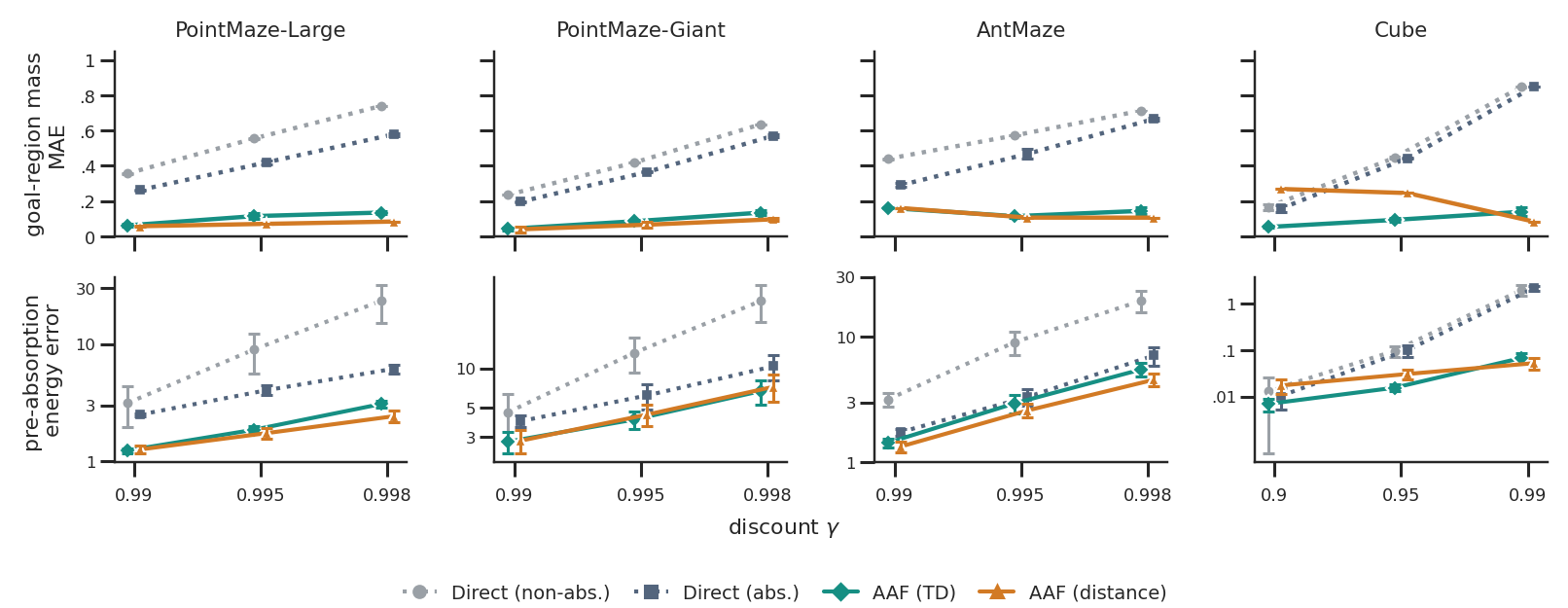}
\caption{Cross-environment estimation under learned target policies. The top row reports goal-region mass MAE
on a linear scale; the bottom row reports pre-absorption successor-measure energy distance on a log scale.
Line style denotes estimator structure: dotted for Direct and solid for AAF. Paired series are slightly
offset horizontally for visibility. Error bars are $95\%$ $t$-intervals over $n=6$ estimator-training
seeds; paired contrasts are given in Appendix~\ref{supp:crossenv-contrast}.}
\label{fig:cross}
\end{figure*}

\subsection{Evaluation across environments}
\label{sec:exp-cross}

We next test whether the advantage persists when the target policy is learned rather than scripted
(Figure~\ref{fig:cross}), across two PointMaze scales and AntMaze for long-horizon navigation, and Cube for
shorter-horizon manipulation. Each task uses the best-performing reference method reported for it: QRL for
PointMaze, HIQL for AntMaze, and GCIQL for Cube, in their OGBench implementations \citep{QRL,HIQL,OGBENCH}.

Under both reported measurements---goal-region mass MAE and pre-absorption energy distance---AAF (TD) has lower
mean error than the absorbing direct SM estimator in all four tasks, including the larger Giant layout, at every
displayed discount. How much discounted mass reaches the goal, and therefore how much either estimator can
misplace, depends on where a task's hitting times fall relative to the geometric horizon
$1/\lvert\ln\gamma\rvert$. AntMaze makes this visible: the direct estimator's goal-atom error is smallest at
$\gamma=.99$, whose horizon its hitting times exceed, and grows as higher discounts bring the goal inside the
horizon. AAF (distance) remains competitive with AAF (TD) in navigation, but its goal-atom mass estimate breaks
down in Cube, where the learned quasimetric does not reliably track the GCIQL policy's hitting time.

We also compared AAF with terminal-masked density-ratio estimators, which learn the pre-absorption measure
without normalizing it and read the goal mass as its missing mass: on PointMaze-Large, they had higher
full-measure error than AAF on average at every discount (Appendix~\ref{supp:masked}).

\subsection{Downstream goal selection and composition}
\label{sec:exp-downstream}

We finally ask whether these estimation gains carry over to two downstream uses. Both are small-scale tests on
PointMaze-Large with the deterministic QRL target policy rather than a full planning pipeline.

\paragraph{Candidate-goal selection.}
We test two decisions over $K=3$ candidate goals with different rewards and hazard exposure
(Table~\ref{tab:goalsel}). Reward-weighted selection balances expected goal reward
against predicted pre-goal hazard exposure, whereas Hazard-avoidance uses hazard exposure alone. Higher
$\gamma$ shifts occupancy toward post-goal visitation, weakening the hazard penalty in reward-weighted
selection.

\begin{table}[t]\centering
\caption{Accuracy of selecting an optimal goal across $\gamma$ ($\uparrow$). Entries are means over $n=8$
estimator-training seeds; paired contrasts with $95\%$ $t$-intervals are given in
Appendix~\ref{supp:goalsel-contrast}.}
\label{tab:goalsel}
\footnotesize
\renewcommand{\arraystretch}{1.04}
\begin{tabular*}{\columnwidth}{@{\extracolsep{\fill}}lcccccc@{}}
\toprule
Selection rule & \multicolumn{3}{c}{Reward-weighted} & \multicolumn{3}{c}{Hazard-avoidance} \\
\cmidrule(lr){2-4}\cmidrule(l){5-7}
& $.99$ & $.995$ & $.998$ & $.99$ & $.995$ & $.998$ \\
\midrule
\multicolumn{7}{@{}l}{\emph{baselines}} \\
Reward-only                  & 0.53 & 0.69 & \textbf{0.89} & 0.43 & 0.43 & 0.43 \\
Reachability-only            & 0.76 & 0.59 & 0.41 & 0.52 & 0.51 & 0.50 \\
\midrule
\multicolumn{7}{@{}l}{\emph{occupancy estimators}} \\
Direct (abs.)                & 0.66 & 0.57 & 0.44 & 0.67 & 0.67 & 0.65 \\
AAF (TD)                     & \textbf{0.77} & \textbf{0.79} & 0.87 & \textbf{0.72} & \textbf{0.72} & \textbf{0.70} \\
\bottomrule
\end{tabular*}
\end{table}

Reward-only uses the known candidate rewards alone and Reachability-only selects the goal with the largest
ground-truth $W$, whereas AAF (TD) and the absorbing direct SM estimator evaluate the full decision
objective. AAF outperforms the direct estimator in both decisions at every discount, and both baselines
except Reward-only at $\gamma=.998$ in reward-weighted selection. This exception is consistent with the
reduced hazard sensitivity at high $\gamma$, where AAF remains close. To see what the pre-absorption measure
adds, we also score candidates by AAF's goal-atom estimate times the reward, which ignores hazard. In
reward-weighted selection, this rule nearly matches AAF's choices at Table~\ref{tab:goalsel}'s small hazard cost
but falls behind as that cost grows (Appendix~\ref{supp:goalsel-contrast}).

\paragraph{Successor-measure composition.}
Because a goal-conditioned successor measure describes occupancy for a given start--goal pair, an on-path
subgoal can replace one long-horizon prediction with two shorter ones. We supply an on-path subgoal $w$, so
learned subgoal selection is not tested, and compare the one-shot $s\to g$ estimate with the composed $s\to w\to g$ estimate
(Appendix~\ref{supp:subgoal-protocol}) against the same $s\to g$ successor measure.

For AAF (TD), one-shot error grows with travel time (Table~\ref{tab:subgoal}). Composition moves the two
estimators in opposite directions: it reduces AAF's error in the mid and far bands while increasing the
absorbing direct estimator's, and the resulting gap widens with goal distance. Most of that gap lies in
goal-atom mass (Appendix~\ref{supp:subgoal}).

\begin{table}[t]
\centering
\caption{Mean full-measure energy error before/after composition through a provided on-path subgoal
($\downarrow$; $n=8$). We group results by target-policy travel time: Near ($6$--$39$), Mid
($40$--$119$), and Far ($\geq120$) steps. Paired contrasts with $95\%$ $t$-intervals are given in
Appendix~\ref{supp:subgoal}.}
\label{tab:subgoal}
\footnotesize
\renewcommand{\arraystretch}{1.04}
\begin{tabular*}{\columnwidth}{@{\extracolsep{\fill}}llccc@{}}
\toprule
& & \multicolumn{3}{c}{Discount $\gamma$} \\
\cmidrule(l){3-5}
Method & Distance & $0.99$ & $0.995$ & $0.998$ \\
\midrule
AAF (TD) & Near & $0.10/0.14$ & $0.06/0.06$ & $0.01/0.01$ \\
         & Mid  & $0.44/0.28$ & $0.31/0.24$ & $0.13/0.10$ \\
         & Far  & $0.96/0.44$ & $1.01/0.38$ & $0.46/0.28$ \\
\addlinespace[1.5pt]
Direct (abs.) & Near & $0.71/0.57$ & $0.88/0.72$ & $0.86/0.72$ \\
              & Mid  & $1.12/1.42$ & $1.44/2.32$ & $1.71/2.99$ \\
              & Far  & $1.71/1.92$ & $2.56/4.44$ & $7.08/9.62$ \\
\bottomrule
\end{tabular*}
\end{table}
\section{Related Work}
\label{sec:related}

\paragraph{Successor-measure estimation.}
In continuous spaces, successor measures can be represented through densities \citep{BLIER} or generative
samples. Classifier and contrastive objectives yield goal-specific density or ratio estimates, which C-Learning
and contrastive RL use for policy learning \citep{CLEARNING,CRL}. Generative methods represent conditional
successor measures with samples and support policy or intention conditioning
\citep{GAMMAMODELS,THAKOOR,TDFLOW,INFOM,SF2,BELLMANDIFF}. For a declared target policy, AAF uses a
goal-specific scalar estimate of discounted hitting and models the normalized pre-absorption measure
generatively.

\paragraph{Goal-hitting structure.}
First-occupancy representations estimate a discounted first-hitting quantity via a stopping recursion \citep{FR},
while Myers et al.\ identify the same quantity as the first-passage factor of discounted goal occupancy
\citep{MYERS24}. We take it as given and ask what is left for the generative model: a normalized pre-absorption measure with
its own shorter recursion. Goal-distance and
quasimetric methods \citep{QRL,TMD} estimate a goal-reaching distance $d$ that, when exact in deterministic
reaching problems, coincides with the hitting time and supplies the corresponding atom mass through
$\gamma^d$. White unifies episodic and continuing tasks through transition-dependent discounts
\citep{WHITE17}; their special case of terminal masking at the goal targets the unnormalized component
$(1-\Wabs)\Mpre$ in Equation~\eqref{eq:factor}, which density-ratio estimators \citep{BLIER,CLEARNING} can
represent. AAF instead keeps goal absorption, which places the missing mass on the goal atom and so makes
this measure learnable with generative models.
\section{Conclusion}
\label{sec:conclusion}
\label{sec:limitations}

In controlled diagnostics, goal-atom under-allocation explains a major part of the widening high-discount
error of direct goal-conditioned successor-measure estimation. AAF addresses it and the bootstrapping problem by
estimating the atom separately and training the normalized pre-absorption measure with a survival-corrected
target. Under scripted and learned target policies it lowers goal-atom and pre-absorption error, and it improves
goal selection and, given a provided subgoal, composition at longer distances.

AAF requires a goal event, entry into a well-defined achievement region, which may occur stochastically;
partial goal attainment and goal-free continuing tasks are outside its scope. By construction it changes little when the goal carries
little discounted mass: its bootstrap coefficient stays near $\gamma$, and its atomic component is negligible.
Because the survival correction uses the goal-atom estimate, the two components are coupled; in our tests,
errors in that estimate affected the full measure mainly through the goal atom. The size of the improvement also varied across
environments and target policies, and what governs that variation remains open.

\section*{Acknowledgments}
This work was partly supported by grants from the IITP (RS-2022-II220951-LBA/10\%,
RS-2022-II220953-PICA/10\%, RS-2026-25553157-MIACC/10\%), the NRF (RS-2024-00353991-SPARC/15\%,
RS-2023-00274280-HEI/15\%, RS-2024-00358416-AutoRL/10\%), the KEIT (RS-2025-25453780/15\%), and the KIAT
(RS-2025-25460896/15\%), funded by the Korean government.
We used generative AI tools to assist with the development of the experimental code and to edit our manuscript
for grammar and clarity. We reviewed the resulting code and edits and take full responsibility for the content
of the paper.

\bibliography{refs}   %

\begin{thebibliography}{25}
\providecommand{\natexlab}[1]{#1}

\bibitem[{Barreto et~al.(2017)Barreto, Dabney, Munos, Hunt, Schaul, van
  Hasselt, and Silver}]{SR}
Barreto, A.; Dabney, W.; Munos, R.; Hunt, J.~J.; Schaul, T.; van Hasselt, H.;
  and Silver, D. 2017.
\newblock Successor Features for Transfer in Reinforcement Learning.
\newblock In \emph{Advances in Neural Information Processing Systems 30
  (NeurIPS)}.

\bibitem[{Blier, Tallec, and Ollivier(2021)}]{BLIER}
Blier, L.; Tallec, C.; and Ollivier, Y. 2021.
\newblock Learning Successor States and Goal-Dependent Values: A Mathematical
  Viewpoint.
\newblock arXiv:2101.07123.

\bibitem[{Dayan(1993)}]{DAYAN}
Dayan, P. 1993.
\newblock Improving Generalization for Temporal Difference Learning: The
  Successor Representation.
\newblock \emph{Neural Computation}, 5(4): 613--624.

\bibitem[{Eysenbach, Salakhutdinov, and Levine(2021)}]{CLEARNING}
Eysenbach, B.; Salakhutdinov, R.; and Levine, S. 2021.
\newblock C-Learning: Learning to Achieve Goals via Recursive Classification.
\newblock In \emph{International Conference on Learning Representations
  (ICLR)}.

\bibitem[{Eysenbach et~al.(2022)Eysenbach, Zhang, Levine, and
  Salakhutdinov}]{CRL}
Eysenbach, B.; Zhang, T.; Levine, S.; and Salakhutdinov, R. 2022.
\newblock Contrastive Learning as Goal-Conditioned Reinforcement Learning.
\newblock In \emph{Advances in Neural Information Processing Systems 35
  (NeurIPS)}.

\bibitem[{Farebrother et~al.(2025)Farebrother, Pirotta, Tirinzoni, Munos,
  Lazaric, and Touati}]{TDFLOW}
Farebrother, J.; Pirotta, M.; Tirinzoni, A.; Munos, R.; Lazaric, A.; and
  Touati, A. 2025.
\newblock Temporal Difference Flows.
\newblock In \emph{Proceedings of the 42nd International Conference on Machine
  Learning (ICML)}, volume 267 of \emph{Proceedings of Machine Learning
  Research}, 16102--16143.

\bibitem[{Janner, Mordatch, and Levine(2020)}]{GAMMAMODELS}
Janner, M.; Mordatch, I.; and Levine, S. 2020.
\newblock Gamma-Models: Generative Temporal Difference Learning for
  Infinite-Horizon Prediction.
\newblock In \emph{Advances in Neural Information Processing Systems 33
  (NeurIPS)}.

\bibitem[{Lipman et~al.(2023)Lipman, Chen, Ben-Hamu, Nickel, and Le}]{LIPMAN}
Lipman, Y.; Chen, R. T.~Q.; Ben-Hamu, H.; Nickel, M.; and Le, M. 2023.
\newblock Flow Matching for Generative Modeling.
\newblock In \emph{International Conference on Learning Representations
  (ICLR)}.

\bibitem[{Lo et~al.(2024)Lo, Roice, Panahi, Jordan, White, Mihucz, Aminmansour,
  and White}]{GSP}
Lo, C.; Roice, K.; Panahi, P.~M.; Jordan, S.~M.; White, A.; Mihucz, G.;
  Aminmansour, F.; and White, M. 2024.
\newblock Goal-Space Planning with Subgoal Models.
\newblock \emph{Journal of Machine Learning Research}, 25(330): 1--57.

\bibitem[{Moskovitz, Wilson, and Sahani(2022)}]{FR}
Moskovitz, T.; Wilson, S.~R.; and Sahani, M. 2022.
\newblock A First-Occupancy Representation for Reinforcement Learning.
\newblock In \emph{International Conference on Learning Representations
  (ICLR)}.

\bibitem[{Myers et~al.(2025)Myers, Zheng, Eysenbach, and Levine}]{TMD}
Myers, V.; Zheng, B.~C.; Eysenbach, B.; and Levine, S. 2025.
\newblock Offline Goal-conditioned Reinforcement Learning with Quasimetric
  Representations.
\newblock In \emph{Advances in Neural Information Processing Systems 38
  (NeurIPS)}.

\bibitem[{Myers et~al.(2024)Myers, Zheng, Dragan, Levine, and
  Eysenbach}]{MYERS24}
Myers, V.; Zheng, C.; Dragan, A.; Levine, S.; and Eysenbach, B. 2024.
\newblock Learning Temporal Distances: Contrastive Successor Features Can
  Provide a Metric Structure for Decision-Making.
\newblock In \emph{Proceedings of the 41st International Conference on Machine
  Learning (ICML)}, volume 235 of \emph{Proceedings of Machine Learning
  Research}, 37076--37096.

\bibitem[{Norris(1997)}]{KILLEDMP}
Norris, J.~R. 1997.
\newblock \emph{Markov Chains}.
\newblock Number~2 in Cambridge Series in Statistical and Probabilistic
  Mathematics. Cambridge: Cambridge University Press.
\newblock ISBN 9780521633963.

\bibitem[{Park et~al.(2025)Park, Frans, Eysenbach, and Levine}]{OGBENCH}
Park, S.; Frans, K.; Eysenbach, B.; and Levine, S. 2025.
\newblock OGBench: Benchmarking Offline Goal-Conditioned Reinforcement
  Learning.
\newblock In \emph{International Conference on Learning Representations
  (ICLR)}.

\bibitem[{Park et~al.(2023)Park, Ghosh, Eysenbach, and Levine}]{HIQL}
Park, S.; Ghosh, D.; Eysenbach, B.; and Levine, S. 2023.
\newblock HIQL: Offline Goal-Conditioned RL with Latent States as Actions.
\newblock In \emph{Advances in Neural Information Processing Systems 36
  (NeurIPS)}.

\bibitem[{Schramm and Boularias(2025)}]{BELLMANDIFF}
Schramm, L.; and Boularias, A. 2025.
\newblock Bellman Diffusion Models for Offline Reinforcement Learning.
\newblock In \emph{18th European Workshop on Reinforcement Learning (EWRL)}.

\bibitem[{Shi, Chen, and Pan(2026)}]{SF2}
Shi, H.; Chen, J.; and Pan, S.~J. 2026.
\newblock Bridging Successor Measure and Online Policy Learning with Flow
  Matching-Based Representations.
\newblock In \emph{International Conference on Learning Representations
  (ICLR)}.

\bibitem[{Stojanovic and Proutiere(2026)}]{SWITCHSM}
Stojanovic, S.; and Proutiere, A. 2026.
\newblock Switching Successor Measures for Hierarchical Zero-Shot Reinforcement
  Learning.
\newblock arXiv:2605.13207.

\bibitem[{Sz\'{e}kely and Rizzo(2013)}]{SZEKELY}
Sz\'{e}kely, G.~J.; and Rizzo, M.~L. 2013.
\newblock Energy statistics: A class of statistics based on distances.
\newblock \emph{Journal of Statistical Planning and Inference}, 143(8):
  1249--1272.

\bibitem[{Thakoor et~al.(2022)Thakoor, Rowland, Borsa, Dabney, Munos, and
  Barreto}]{THAKOOR}
Thakoor, S.; Rowland, M.; Borsa, D.; Dabney, W.; Munos, R.; and Barreto, A.
  2022.
\newblock Generalised Policy Improvement with Geometric Policy Composition.
\newblock In \emph{Proceedings of the 39th International Conference on Machine
  Learning (ICML)}, volume 162 of \emph{Proceedings of Machine Learning
  Research}, 21272--21307.

\bibitem[{Touati and Ollivier(2021)}]{FB}
Touati, A.; and Ollivier, Y. 2021.
\newblock Learning One Representation to Optimize All Rewards.
\newblock In \emph{Advances in Neural Information Processing Systems 34
  (NeurIPS)}.

\bibitem[{Venugopal et~al.(2026)Venugopal, Chen, Wu, Zheng, Eysenbach, and
  Schneider}]{ORS}
Venugopal, A.; Chen, J.; Wu, X.; Zheng, C.; Eysenbach, B.; and Schneider, J.
  2026.
\newblock Occupancy Reward Shaping: Improving Credit Assignment in Offline
  Goal-Conditioned Reinforcement Learning.
\newblock In \emph{International Conference on Learning Representations
  (ICLR)}.

\bibitem[{Wang et~al.(2023)Wang, Torralba, Isola, and Zhang}]{QRL}
Wang, T.; Torralba, A.; Isola, P.; and Zhang, A. 2023.
\newblock Optimal Goal-Reaching Reinforcement Learning via Quasimetric
  Learning.
\newblock In \emph{Proceedings of the 40th International Conference on Machine
  Learning (ICML)}, volume 202 of \emph{Proceedings of Machine Learning
  Research}.

\bibitem[{White(2017)}]{WHITE17}
White, M. 2017.
\newblock Unifying Task Specification in Reinforcement Learning.
\newblock In \emph{Proceedings of the 34th International Conference on Machine
  Learning (ICML)}, volume~70 of \emph{Proceedings of Machine Learning
  Research}, 3742--3750.

\bibitem[{Zheng et~al.(2026)Zheng, Park, Levine, and Eysenbach}]{INFOM}
Zheng, C.; Park, S.; Levine, S.; and Eysenbach, B. 2026.
\newblock Intention-Conditioned Flow Occupancy Models.
\newblock In \emph{International Conference on Learning Representations
  (ICLR)}.

\end{thebibliography}

\appendix

\section{Derivations}
\label{supp:app-derivations}
\subsection{Exact Pre-Absorption Change of Measure}
\label{supp:preabs-change}

This section gives the full change-of-measure derivation underlying the goal-adaptive recursion in the main text. The hitting time $\hit$ and the absorption it induces are the classical objects of an absorbing chain
\citep[\S1.3]{KILLEDMP}; what follows derives the measure that survives it. Fix a non-goal conditioning tuple $z=(s,a,g)$, let $z'=(s',a',g)$ follow the target-policy kernel
$P_\pi(\cdot\mid z)$. Write $q(z):=1-\Wabs(z)$ for the remaining pre-absorption mass and define the
unnormalized pre-absorption submeasure
\begin{equation}
  \begin{aligned}
  U_z(A)
  &:=\PP(S_T\in A,T<\hit\mid z)\\
  &=q(z)\Mpre(A\mid z),
  \end{aligned}
  \label{supp:eq:udef}
\end{equation}
where $T\sim\operatorname{Geom}(1-\gamma)$ is independent of the trajectory. We use the convention
$\Wabs(z)=1$ on the goal region, so $q(z)=0$ and $U_z$ is the zero measure there.

If $T=0$, which occurs with probability $1-\gamma$, the sampled state is $s$. Conditional on $T\ge1$, the
residual clock $T-1$ has the same geometric law. First-step conditioning and
Equation~\eqref{supp:eq:udef} therefore give the following identity of measures:
\begin{equation}
  \begin{aligned}
  q(z)\Mpre(z)
  &=(1-\gamma)\delta_s\\
  &\quad+\gamma\E_{z'\sim P_\pi(\cdot\mid z)}[q(z')\Mpre(z')].
  \end{aligned}
  \label{supp:eq:unnormpre}
\end{equation}
Transitions into the goal contribute zero to the second term because $q(z')=0$ there.

Let $c(z):=\E_{P_\pi(\cdot\mid z)}[q(z')]$. Taking total mass in
Equation~\eqref{supp:eq:unnormpre} gives
\begin{equation}
  q(z)=(1-\gamma)+\gamma c(z).
  \label{supp:eq:massrec}
\end{equation}
Because $q(z)=1-\Wabs(z)$, Equation~\eqref{supp:eq:massrec} also gives
$\gamma c(z)=\gamma-\Wabs(z)$. By definition, $q(z)=\Pr(T<\hit\mid z)$, while
$\gamma c(z)=\Pr(T\ge1,T<\hit\mid z)$ is the probability that the geometric clock continues beyond the
current state while its sampled time remains pre-absorption. Consequently, within the normalized
pre-absorption measure, the continuation branch has conditional mixture weight
\begin{equation}
  \gp(z):=\Pr(T\ge1\mid T<\hit,z)
  =\frac{\gamma c(z)}{q(z)}
  =\frac{\gamma-\Wabs(z)}{1-\Wabs(z)}.
  \label{supp:eq:adaptivegamma}
\end{equation}

When $c(z)>0$, define the survival-reweighted kernel
\begin{equation}
  \widetilde P_\pi(dz'\mid z)
  :=\frac{q(z')}{c(z)}P_\pi(dz'\mid z).
  \label{supp:eq:survivalkernel}
\end{equation}
Equation~\eqref{supp:eq:massrec} implies
$1-\gp(z)=(1-\gamma)/q(z)$. Dividing Equation~\eqref{supp:eq:unnormpre} by $q(z)$ and using
Equations~\eqref{supp:eq:adaptivegamma}--\eqref{supp:eq:survivalkernel} therefore gives
\begin{equation}
  \Mpre(z)=(1-\gp(z))\delta_s
  +\gp(z)\E_{z'\sim\widetilde P_\pi(\cdot\mid z)}[\Mpre(z')].
  \label{supp:eq:normalizedpre}
\end{equation}
Thus the reduced coefficient and the reweighted kernel are inseparable parts of the same conditional
measure. When the target-policy kernel has a single successor, the weight cancels: for a non-goal successor
$\widetilde P_\pi$ coincides with $P_\pi$, whereas for a goal successor $\gp(z)=0$ and the choice of
$\widetilde P_\pi$ is immaterial. More generally, reweighting changes the target only where successors differ
in remaining pre-absorption mass. If $c(z)=0$, then $\Wabs(z)=\gamma$, $\gp(z)=0$, and
Equation~\eqref{supp:eq:normalizedpre} reduces to $\Mpre(z)=\delta_s$; the choice of
$\widetilde P_\pi(\cdot\mid z)$ is immaterial.

\subsection{Conditional Target and the Per-Input Normalizer}
\label{supp:weighted-training}

The exact population recursion can also be written without sampling from the reweighted kernel. For a sampled
transition $z'=(s',a',g)$, define
\begin{equation}
  m(z'):=\mathbf 1[s'\notin G_g](1-\Wabs(z')).
  \label{supp:eq:survivalmass}
\end{equation}
Then Equation~\eqref{supp:eq:unnormpre} is equivalent to
\begin{equation}
  \Mpre(z)=\frac{(1-\gamma)\delta_s
  +\gamma\E_{z'}[m(z')\Mpre(z')]}
  {1-\Wabs(z)}.
  \label{supp:eq:populationtarget}
\end{equation}
The numerator has total mass $1-\Wabs(z)$, exactly the denominator in
Equation~\eqref{supp:eq:populationtarget}. The right-hand side is therefore a unit-mass probability measure.
In particular, the pointwise population target is the normalized conditional measure $\Mpre$, not the
unnormalized submeasure $U_z$.

Stage~2 of the algorithm uses the numerator-weighted form associated with
Equation~\eqref{supp:eq:populationtarget}, replacing $m(z')$ by the learned plug-in weight
$\widehat m(z'):=\mathbf 1[s'\notin G_g](1-\widehat W(z'))$. It does not multiply each conditional loss by
$1/[1-\widehat W(z)]$. Fix a frozen atom-mass field $\widehat W$ and a non-goal conditioning tuple $z$ for which
this factor is finite and positive. Multiplying the conditional loss by that factor rescales it by a positive
constant and therefore leaves its conditional minimizer unchanged. This invariance concerns only the
current-input multiplier: the minimizer still depends on $\widehat W$ through the successor weights
$\widehat m(z')$. Moreover, $1-\widehat W(z)$ equals the plug-in numerator's total mass only when $\widehat W$
satisfies the population goal-mass recursion. When $\widehat W=W$ and the Stage~2 population recursion is
solved, its fixed point is the normalized pre-absorption measure $\Mpre$ derived above. A transition sampled
from $P_\pi(\cdot\mid z)$ thus supplies the weighted update used in Algorithm~1: weight $1-\gamma$ for the
current-state target and $\gamma\widehat m(z')$ for the bootstrap target.

With shared parameters, however, omitting this multiplier is not globally inert: relative to the plug-in-scaled
objective, the unscaled loss assigns less relative weight to inputs with larger $\widehat W(z)$.
In the flow implementation, it does not make the generated measure unnormalized, because each output remains
a pushforward of a normalized base distribution. Thus the implementation changes cross-input optimization
weighting rather than the normalization of each output measure. This is also distinct from normalizing each
sampled two-component target before averaging, which would generally be incorrect because $m(z')$ is random.

\subsection{Finite-State Consistency Check}
\label{supp:spectral}

The finite tabular case gives a direct matrix check of the stopping-time factorization. Fix a goal and target
policy, collapse the goal region to one absorbing state, and order the non-goal states first:
\begin{equation}
  P=\begin{bmatrix}Q&r\\0&1\end{bmatrix},
  \label{supp:eq:blockkernel}
\end{equation}
where $Q$ is the substochastic non-goal kernel and $r$ gives one-step absorption probabilities. For a non-goal
start $s$, block inversion of the normalized successor matrix
$\mathbf M_\gamma=(1-\gamma)(I-\gamma P)^{-1}$ gives
\begin{align}
  \mathbf U_\gamma(s)
  &=(1-\gamma)e_s^\top(I-\gamma Q)^{-1},
  \label{supp:eq:tabularu}\\
  W_\gamma(s)
  &=\gamma e_s^\top(I-\gamma Q)^{-1}r.
  \label{supp:eq:tabularw}
\end{align}
Expanding the second inverse shows
$W_\gamma(s)=\sum_{j\ge0}\gamma^{j+1}e_s^\top Q^jr=\E_s[\gamma^{\hit}]$.
Moreover, $\mathbf U_\gamma(s)$ has total mass $1-W_\gamma(s)$, and
\[
  \mathbf M_\gamma(\cdot\mid s)
  =\mathbf U_\gamma(s)+W_\gamma(s)\delta_g.
\]
Thus $\mathbf U_\gamma(s)/(1-W_\gamma(s))$ is exactly the normalized pre-absorption measure from
Appendix~\ref{supp:preabs-change}. This finite-state calculation is only a consistency check of the
factorization and conditioning; it does not assert a spectral or optimization guarantee for the learned
nonlinear estimator.

\section{Experimental Setup and Protocols}
\label{supp:app-setup}
\subsection{Experimental Settings}
\label{supp:experimental-settings}

\paragraph{Tasks, target policies, and seed scope.}
We use the public offline datasets for four OGBench tasks: \texttt{pointmaze-large-navigate-v0} (primary),
\texttt{pointmaze-giant-navigate-v0}, \texttt{antmaze-large-navigate-v0}, and \texttt{cube-single-v0}.
The learned-policy studies use one released target-policy checkpoint per task---QRL for PointMaze, HIQL for
AntMaze, and GCIQL for Cube \citep{OGBENCH}. Accordingly, intervals over the six flow and scalar-head training
seeds measure estimator-training variation, not target-policy variation. The controlled PointMaze study in
Figure~2 of the main text instead uses a scripted oracle policy: breadth-first search over the full maze selects a shortest-path
waypoint, which proportional control follows with Gaussian action noise of standard deviation $0.25$.

\paragraph{Training-goal sampling.}
For navigation, each transition receives a goal from the standard OGBench mixture: the current state with
probability $0.2$, a future state in the same trajectory at a geometric offset with parameter $1-\gamma$ with
probability $0.5$, or a uniformly sampled dataset state with probability $0.3$. Cube retains this mixture for
AAF's scalar TD goal-mass head. For the generative-measure comparison, however, both Direct SM and AAF's
pre-absorption estimator use matched carry goals: a conditioning input is drawn from an object-carry segment
and paired with the object position at that segment's end. This avoids nearly trivial goals from long
stationary portions and random goals unsupported by an observed within-subtask carry. The scalar head retains
the standard mixture because its at-goal boundary transitions and negative goals provide training targets
across the scalar head's output range. Thus both generative estimators share one goal-sampling scheme, while
the scalar component uses the scheme suited to its distinct training target.

\paragraph{Discounts, rollout caps, and ground truth.}
The discount sets reflect task time scales. Maze geodesic diameters are approximately $304$ steps in
PointMaze-Large, $496$ in PointMaze-Giant, and $532$ in AntMaze, compared with tested effective horizons of
$100$, $200$, and $500$ steps. In Cube, the target policy reaches the object goal in a median of $17$ steps and
at most $34$, compared with horizons of $10$, $20$, and $100$; the largest discount therefore places most mass
on the goal atom. Protocol-specific rollout caps are listed in Table~\ref{supp:tab:config} and specified again
for the downstream studies below.

The target measure absorbs on goal contact. For a rollout that does not hit by cap $H$, the unobserved tail has
total discounted weight at most $\gamma^H$, and the ground-truth goal-atom mass without numerical flooring,
$\Wabs=\E[\gamma^{\hit}\mathbf 1[\hit<\infty]]$ assigns that rollout no goal mass. Controlled PointMaze places a
post-end geometric-time sample at the last visited state. Learned-policy PointMaze and AntMaze instead retain
the whole observed non-hitting path with normalized $\gamma^k$ weights; Cube densely resamples its observed
states. These conventions assign no phantom goal mass, but do not imply invariance to the cap or overflow rule.
Ground-truth weighted point measures are evaluated by weighted energy distance without additional resampling.

Learned PointMaze and AntMaze policies are deterministic conditional on the initial state, action, and goal, so
one rollout fixes the trajectory and its geometric weights are evaluated directly. Controlled PointMaze uses
$30$, $45$, and $120$ rollouts per instance at $\gamma=.99,.995,.998$, respectively. The non-hitting rule is
used for $9.4\%$ of PointMaze-Large and $12.6\%$ of PointMaze-Giant evaluation instances; AntMaze retains
non-hitting instances in the common evaluation set. Cube uses $16$ rollouts per instance, all of which reach before the cap.

\paragraph{Evaluation sets and data separation.}
A goal is reached within an $xy$-radius of $1.0$ in PointMaze and $0.5$ in AntMaze, or an object-position radius
of $0.04$ in Cube, matching OGBench's success tolerance. Direct SM uses the same region to read induced goal
mass. No evaluation label enters estimator training: evaluation targets are generated after training by
target-policy rollouts, while estimators see only offline transitions and their temporal-difference targets.
Within each study, every estimator and metric uses the same evaluation instances and target trajectories;
non-hitting instances are retained, with no reached-only or estimator-specific filter. Controlled Figure~2
additionally uses the joint, comparison-wide sample-adequacy criterion described under Configuration, so
all arms in a comparison are scored on the same retained instances.

\emph{PointMaze.} Training is in-pool: the OGBench goal mixture covers all free cells and evaluation instances
come from the same trajectories, so an evaluation conditioning tuple may also occur during training. Its
goal-cell fit/evaluation partition prevents label leakage in the distance diagnostic, but is not a train--test
split. \emph{AntMaze.} The training goal mixture withholds $34\%$ of goal cells, and each evaluation set is
drawn only from those cells. At each discount, $128$ candidate evaluation instances are formed and each predicted measure is
represented by $400$ samples; the held-out evaluation side of the distance-fit split is common to every estimator
and metric in that study. \emph{Cube.} Nonterminal transitions are split into disjoint training and evaluation
halves. A fixed candidate set of $64$ evaluation instances from the latter half is split by source episode into equal
distance-fit and evaluation subsets, leaving $32$ scored instances, each paired with its trajectory's future
subtask-end carry target. We therefore interpret comparisons only within task-specific evaluation sets and do not
compare absolute error levels across tasks.

\paragraph{Distance-based goal-mass diagnostic.}
This diagnostic linearizes effective hitting time as $\bar\hit\approx1+\alpha d$ and predicts
$\Wabs=\gamma^{\,1+\alpha d}$. Before fitting, each candidate set is partitioned outcome-independently into
disjoint fit and evaluation subsets---by goal cell for mazes and by source episode for Cube. On the fit subset,
$\alpha$ is estimated by unregularized least squares through the origin, regressing
$\log_\gamma\bar w-1$ on distance $d$, where $\bar w$ is the rollout-derived atom label. The constraint fixes
the intercept only; $\alpha$ is refit for every discount and distance-estimator realization. PointMaze trains
the distance estimator separately for each estimator seed, whereas AntMaze uses a fixed seed-0 QRL distance
estimator and Cube a fixed ensemble with seeds 0, 1, and 2. Consequently, AntMaze and Cube AAF (distance)
values condition on fixed distance estimators; their zero-width bars do not measure variation from training
those estimators. Their pre-absorption flows still use six seeds. Figure~2(b)'s matched Direct--AAF(TD)
contrast uses the controlled oracle evaluation set. AAF
(distance), which uses rollout labels for fitting, is a separate label-assisted diagnostic on its held-out
evaluation subset and is not part of that matched contrast. Figure~3's fixed qualitative pair is not used in
any quantitative comparison.

\paragraph{Software and compute.}
Experiments use JAX 0.6.2 with Flax 0.10.7 and Optax 0.2.8 under Ubuntu 22.04, on two hosts: an AMD EPYC
7742 with $503$\,GiB of memory and A100-40GB GPUs, and an AMD EPYC 7452 with $1007$\,GiB and RTX
4090-24GB GPUs. For the PointMaze-Large learned-policy study, one discount---all reported estimator variants
and six seeds, training and evaluation---takes $86$--$90$ minutes on one A100-40GB GPU. The configurations
and the code that consumes them are submitted with this supplementary material.

\subsection{Estimator Implementation}
\label{supp:flow-implementation}

AAF does not require a particular parameterization of the normalized pre-absorption estimator. In our
experiments, we use the endpoint-interpolation, exponential-moving-average (EMA) velocity-distillation variant
of temporal-difference conditional flow matching used by InFOM~\citep{TDFLOW,INFOM}. This is a
$\mathrm{TD}^2$-style update: the future branch bootstraps both its sample and its velocity target, evaluating
the target field along the straight interpolation to an EMA-generated endpoint. Let $v_\theta(x,t,z)$ be
the online velocity field and $v_{\bar\theta}(x,t,z)$ its EMA target. For a replay
transition $(z,z')$, with $z=(s,a,g)$, $z'=(s',a',g)$, and $s\notin G_g$, sample
$t\sim\operatorname{Unif}[0,1]$ and independent $\epsilon_c,\epsilon_f\sim\mathcal N(0,I)$. A stopped-gradient
bootstrap sample and the two interpolation paths are
\begin{equation}
  \begin{aligned}
  X'&=\operatorname{sg}\!\left(F_{\bar\theta}(\epsilon_f;z')\right),\\
  x_t^c&=t s+(1-t)\epsilon_c,\\
  x_t^f&=tX'+(1-t)\epsilon_f,
  \end{aligned}
  \label{supp:eq:flowpaths}
\end{equation}
where $F_{\bar\theta}(\cdot;z')$ denotes integration of the target velocity field and
$\operatorname{sg}$ stops gradients. Let $d_x$ be the dimension of the predicted state, and define
\begin{align}
  \ell_{\mathrm{cur}}
  &:=\frac{1}{d_x}\left\|(s-\epsilon_c)-v_\theta(x_t^c,t,z)\right\|_2^2,
  \label{supp:eq:currentflowloss}\\
  \ell_{\mathrm{boot}}
  &:=\frac{1}{d_x}\left\|v_{\bar\theta}(x_t^f,t,z')
       -v_\theta(x_t^f,t,z)\right\|_2^2.
  \label{supp:eq:bootstrapflowloss}
\end{align}
With a separately estimated, frozen atom mass $\widehat W$, the loss used to train the pre-absorption flow is
\begin{equation}
  \begin{aligned}
  \mathcal L_{\mathrm{pre}}(\theta)
  &=\E_{\substack{(z,z')\sim\mathcal D,\ s\notin G_g\\
                   t,\epsilon_c,\epsilon_f}}
    \Bigl[(1-\gamma)\ell_{\mathrm{cur}}\\
  &\qquad+\gamma\,\mathbf 1[s'\notin G_g]
    \bigl(1-\widehat W(z')\bigr)\ell_{\mathrm{boot}}\Bigr].
  \end{aligned}
  \label{supp:eq:implementedflowloss}
\end{equation}
The target velocity field and its generated sample are not differentiated through. The factor multiplying
$\ell_{\mathrm{boot}}$ is the sample form of $m(z')$ in
Equation~\eqref{supp:eq:survivalmass}; hence Equation~\eqref{supp:eq:implementedflowloss} is the flow-matching
instantiation of the weighted update in Algorithm~1, rather than an additional definition of AAF.

The target parameters $\bar\theta$ of the pre-absorption flow are a Polyak (exponential-moving-average) copy
of the online parameters, updated after each step as $\bar\theta\leftarrow\tau_{\mathrm{pre}}\theta
+(1-\tau_{\mathrm{pre}})\bar\theta$ with $\tau_{\mathrm{pre}}=0.005$. The scalar goal-atom mass head of
Algorithm~1 uses the same scheme, with its own target parameters $\bar\phi$ and $\tau_{W}=0.01$.

\paragraph{Baselines without atom separation.}
The direct SM estimators use the same backbone and the same $(1-\gamma,\gamma)$ temporal-difference weighting,
but target the entire successor measure rather than its normalized pre-absorption factor:
\begin{equation}
  \mathcal L_{\mathrm{dir}}(\theta)
  =\E_{\substack{(z,z')\sim\mathcal D\\ t,\epsilon_c,\epsilon_f}}
  \left[(1-\gamma)\ell_{\mathrm{cur}}+\gamma\,\ell_{\mathrm{boot}}\right],
  \label{supp:eq:directflowloss}
\end{equation}
with $X'$ in Equation~\eqref{supp:eq:flowpaths} drawn from the direct estimator itself. The absorbing variant
replaces $X'$ by the goal $g$ whenever the transition enters, or has already entered, $G_g$, thereby targeting
the goal-absorbed successor measure. The non-absorbing control instead follows the unmodified target-policy
continuation after goal achievement and targets its discounted successor measure. It may place ordinary visitation
mass in the goal region, but that mass is not analytically retained at the absorbing representative $g$.
Thus, for this control, goal-region mass is a discounted dwell quantity rather than the absorbing hitting
mass $W_\gamma$.
Consequently, the contrast between these two variants characterizes the effect of enforcing goal absorption;
it is not an accuracy comparison on a shared estimand. The absorbing direct SM estimator and AAF do share the
goal-absorbed estimand. They differ in that the former learns the entire successor measure with
Equation~\eqref{supp:eq:directflowloss}, whereas AAF separates the goal-atom mass and uses the survival factor
$m(z')$ in Equation~\eqref{supp:eq:implementedflowloss}.

We use the unscaled loss in Equation~\eqref{supp:eq:implementedflowloss} in all reported experiments.
Restoring the floored plug-in multiplier $1/\max\{1-\widehat W(z),10^{-3}\}$ leaves each conditioning tuple's
conditional minimizer unchanged but reweights tuples against one another. We compare these choices in a paired
ablation in the controlled PointMaze setting of Figure~2: the same scripted oracle target policy, training-goal
scheme, data budget, discounts, evaluation set and seeds, so the compared variants differ only in this scalar.
Table~\ref{supp:tab:inputnorm} reports the resulting change in pre-absorption energy distance.

\begin{table}[t]
\centering
\footnotesize
\caption{Effect of learned-$\widehat W$ floored plug-in per-input scaling on PointMaze pre-absorption energy distance
($\Delta E=E_{\mathrm{plug\text{-}in}}-E_{\mathrm{unscaled}}$; lower is better). Values are paired means with
$95\%$ $t$-intervals over $n=6$ estimator-training seeds.}
\label{supp:tab:inputnorm}
{\setlength{\tabcolsep}{2.5pt}
\begin{tabular}{lccc}
\toprule
$\gamma$ & Near $\Delta E$ & Mid $\Delta E$ & Far $\Delta E$ \\
\midrule
.990 & $-.001\ [-.050, .047]$ & $.290\ [ .236, .344]$ & $.335\ [ .153, .518]$ \\
.995 & $-.004\ [-.059, .052]$ & $.377\ [ .268, .487]$ & $.256\ [ .079, .434]$ \\
.998 & $-.012\ [-.113, .088]$ & $.522\ [ .312, .731]$ & $.224\ [-.039, .486]$ \\
\bottomrule
\end{tabular}}
\end{table}

\begin{table*}[t]
\centering
\small
\caption{Estimator configuration for the learned-policy studies, as recorded in the saved experiment configurations. The
controlled PointMaze study uses the same model and optimizer settings but $150$k training rows for both
components. PointMaze caps are listed as learned-policy/controlled/downstream. Gradient-step counts are per
model, estimator, and discount.}
\label{supp:tab:config}
\begin{tabular*}{\textwidth}{@{\extracolsep{\fill}}llll@{}}
\toprule
Setting & PointMaze & AntMaze & Cube \\
\midrule
\multicolumn{4}{@{}l}{\emph{Velocity field (shared by Direct SM and AAF)}} \\
Hidden layers & $3\times256$, LayerNorm & $3\times256$, LayerNorm & $3\times256$, LayerNorm \\
State--goal encoding & RFF state ($64$) + norm. goal & raw obs. + raw $xy$ goal & raw obs. + raw object goal \\
Optimizer & Adam, $3\times10^{-4}$ & Adam, $3\times10^{-4}$ & Adam, $3\times10^{-4}$ \\
Target network & EMA, $0.005$ & EMA, $0.005$ & EMA, $0.005$ \\
Batch & $256$ & $512$ & $512$ \\
Parameters & $160$k & $153$k & $153$k \\
\addlinespace[2pt]
\multicolumn{4}{@{}l}{\emph{Scalar goal-atom mass head (AAF only)}} \\
Hidden layers & $2\times256$ & $2\times256$, LayerNorm & $2\times256$, LayerNorm \\
Output & sigmoid, $[0,1]$ & sigmoid, $[0,1]$ & sigmoid, $[0,1]$ \\
Optimizer & Adam, $3\times10^{-4}$ & Adam, $3\times10^{-4}$ & Adam, $3\times10^{-4}$ \\
Parameters & $84$k & $78$k & $77$k \\
\addlinespace[2pt]
\multicolumn{4}{@{}l}{\emph{Training and evaluation}} \\
Gradient steps per model & $30{,}000$ & $30{,}000$ & $30{,}000$ \\
Velocity-field training rows & $40$k & $150$k & $2$k \\
Scalar-head training rows (AAF) & $40$k & $150$k & $32$k \\
Evaluation rollout cap $H$ & $1000/600/4000$ & $700$ & $140$ \\
Bootstrap rollout & $25$ steps & $25$ steps & $25$ steps \\
Sampling & Euler, $100$ steps & Euler, $100$ steps & Euler, $100$ steps \\
Estimation seeds & $6$ & $6$ & $6$ \\
\bottomrule
\end{tabular*}
\end{table*}

The mean change was non-negative in every cell and consistently positive at mid distance. In the setting used
for the main comparison, the floored plug-in form therefore showed no empirical improvement over the unscaled form
used in the reported experiments. This characterization concerns one environment, one target policy, and a
learned-$\widehat W$ floored plug-in multiplier rather than exact population normalization.

\paragraph{Configuration.}
Table~\ref{supp:tab:config} lists the saved experiment configurations. The pre-absorption flow and the
direct SM estimator share one velocity-field architecture and optimizer, so a comparison between them varies
the training target rather than the model. The scalar goal-atom mass head is the only extra model AAF trains; it is
about half the flow's parameter count and is trained in a separate stage, so sharing a backbone does not by
itself equalize total updates.

The three panels of controlled Figure~2 come from separate studies with fixed evaluation sets: panel (a)
evaluates the full measure, panel (b) uses inference-only goal-mass estimates, and panel (c) evaluates the
pre-absorption component. Comparisons and intervals are computed only within each evaluation set. The matched
Direct--AAF(TD) comparisons exclude the label-assisted diagnostic variants, and we do not form numerical
differences across panels. An evaluation instance is retained only when every estimator included in its
comparison supplies at least two pre-absorption samples; this criterion is fixed without inspecting errors.

\paragraph{Training-budget scope.}
Hyperparameters are not tuned separately by estimator variant. Direct SM and AAF's pre-absorption estimator share
the velocity-field architecture, optimizer, gradient-step budget, and training rows. In Cube, both velocity
fields use the same $2$k carry-goal rows, while AAF additionally trains its scalar head for $30$k steps on
$32$k standard-mixture rows that supply at-goal boundary and negative examples. The Cube comparison therefore
tests the complete component-specific AAF recipe, not an equal-data isolation of the atom parameterization.

\begin{figure*}[!t]
\centering
\includegraphics[width=0.98\textwidth]{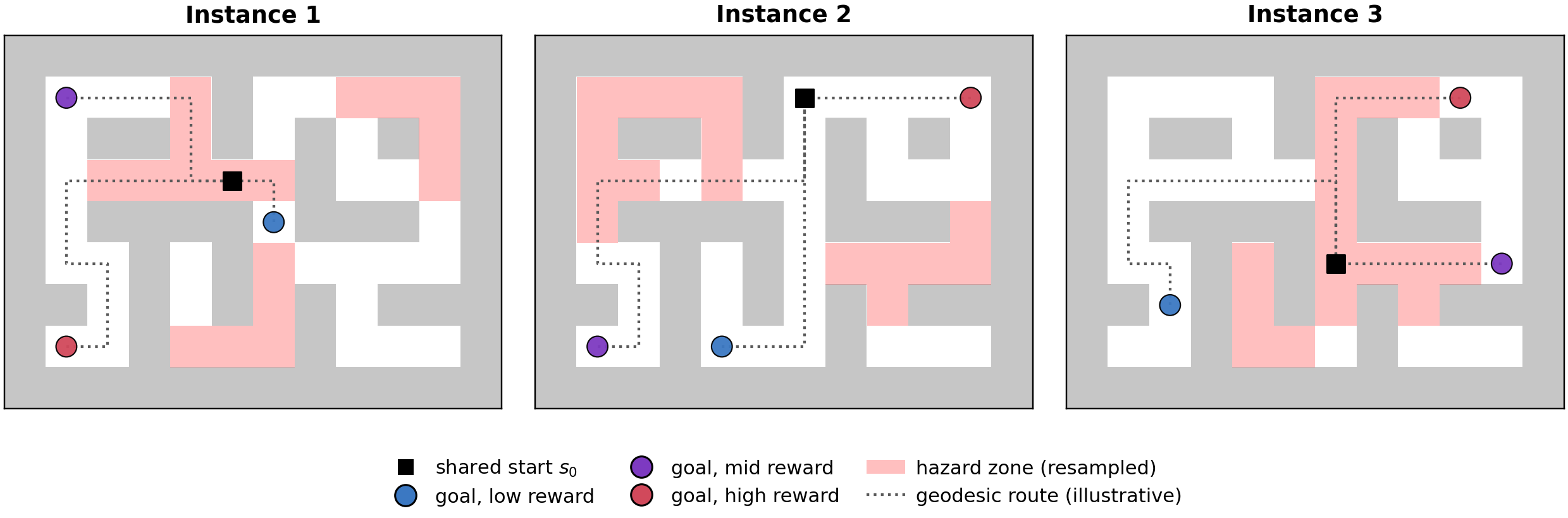}
\caption{Goal-selection task setup. Each instance shares a start $s_0$ (square) and offers $K=3$ goals
(circles), coloured by qualitative reward level (low/mid/high), over a resampled hazard zone (pink).
Dotted lines show illustrative
geodesic routes; a goal counts as reached inside its ball. In reward-weighted selection, the decision trades
reachability $W$ against reward $R$ and hazard cost, so neither reward alone nor reachability alone is
sufficient.}
\label{supp:fig:goalsel}
\end{figure*}

\begin{figure*}[!t]
\centering
\includegraphics[width=0.98\textwidth]{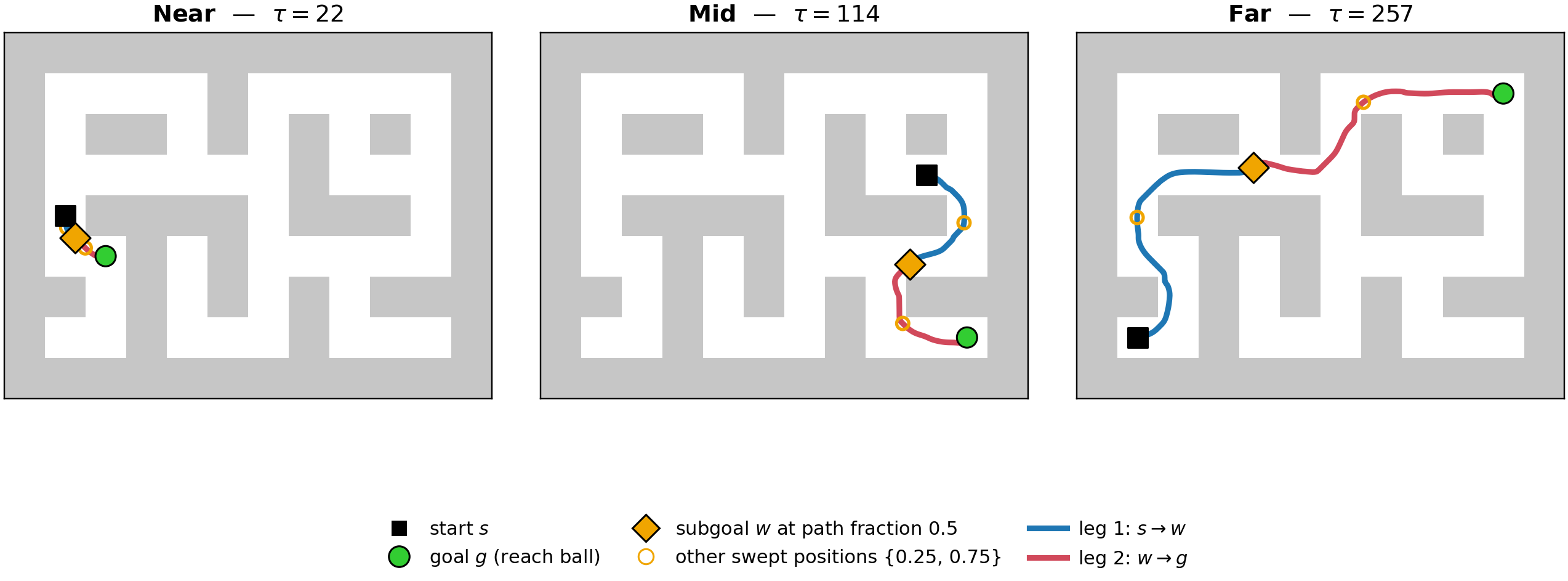}
\caption{Subgoal-composition task setup. For a start $s$ (square) and goal $g$ (green), the deterministic QRL
trajectory (travel time $\tau$, banded near/mid/far) is split at a supplied on-path subgoal $w$ (diamond, at
path fraction $0.5$) into leg~1 ($s\to w$) and leg~2 ($w\to g$); open circles mark the swept subgoal fractions
$\{0.25,0.75\}$. All panels use the same spatial scale. The two leg successor measures are composed,
$M(s\mid w)\circ M(w\mid g)$, to predict the one-shot
$s\to g$ successor measure.}
\label{supp:fig:subgoalsetup}
\end{figure*}

The velocity field uses GELU activations followed by LayerNorm after each hidden activation, whereas the
goal-atom mass head uses ReLU hidden activations and a sigmoid output. PointMaze uses a single Fourier projection
drawn at scale $4.0$ with fixed projection seed $0$, shared across estimator seeds. Target policies use the
original OGBench implementations and deterministic evaluation (temperature $0$), with checkpoints saved at
$10^{6}$ steps for QRL and GCIQL and $8\times10^{5}$ steps for HIQL. Adam uses the Optax defaults apart from
the stated learning rate, and no gradient clipping or weight decay is used. Predicted-state coordinates are
min--max normalized to $[-1,1]$ using maze free-cell bounds in PointMaze and AntMaze and observed
object-position bounds in Cube. PointMaze encodes the normalized current-state coordinates with $64$ fixed
random Fourier features and concatenates the normalized goal coordinates. AntMaze concatenates the raw
$29$-D observation with the raw $xy$ goal, whereas Cube concatenates the raw $28$-D observation with the raw
$3$-D object goal. Actions and the log horizon are supplied separately in all three environments. Within each
environment, the direct SM estimator and both AAF components use the same state--goal encoding.

\paragraph{Implementation checks.}
The submitted tests fix the evaluation conventions: the goal region is a closed ball, so
a point on its boundary counts as absorbed; the goal-region mass read out from a direct SM estimator agrees
with the same quantity obtained by counting; all-inside and all-outside sample clouds return mass $1$ and
$0$; and a non-finite cloud yields an undefined value rather than zero. For the composition operator of
Appendix~\ref{supp:subgoal-protocol}, the tests check the mass split of
Equation~\eqref{supp:eq:compose} and its goal-atom mass $\Wabs(s,w)\Wabs(w,g)$ on synthetic legs, and the
convention stated there at $\Wabs(s,w)\in\{0,0.5,1\}$: a required component with no support leaves the
composition undefined instead of renormalizing the surviving one. On the scoring side, the weighted energy
distance reduces to its unweighted form under uniform weights. Learned-policy PointMaze pre-absorption scoring
resamples the predicted samples outside the goal region to a common count rather than excluding an instance
when few such samples remain; if none remain, it represents the prediction by samples at the goal. The
submitted scoring code also reproduces previously saved per-instance evaluation results. These checks cover the analytic
targets, the goal-mass measurement conventions, and the scoring path; the accuracy of the learned estimators is what the
reported experiments measure.

\newpage
\subsection{Goal-Selection Protocol}
\label{supp:goalsel}

The main-paper goal-selection study uses \texttt{pointmaze-large-navigate-v0} under the
deterministic QRL policy, with target-policy rollouts capped at $H=4000$ steps. A pair whose rollout does not reach the goal within the cap receives the
target value $W=0$; at the largest discount, omitted post-cap atom weight is at most
$.998^{4000}\approx3.3\times10^{-4}$. From a shared start $s_0$ the decision picks the best of $K=3$ candidate
goals, each a true reach ball $\{\,x:\lVert x-g\rVert\le\text{tol}\,\}$ with a reward $R\in\{0.7,1,1.4\}$. For
each seed, we fix an evaluation set of $20$ starts with $6$ candidate goals per start before scoring, and
generate eight geometry-only hazard maps, each formed as the union of three graph-radius-two neighborhoods
centered at uniformly sampled free cells. A decision instance samples a start from this set, $K=3$ of that
start's candidate goals without replacement, and one of the eight hazard maps; it removes each candidate's goal
cell from the map and sets the hazard cost $c(x)=0.2$ on the remaining hazard cells and $c(x)=0$ elsewhere.

The reward-weighted rule balances goal reward against hazard exposure before the goal. For a candidate with
reward $R$, the true decision score is $V=WR-(1-\gamma)\sum_{t<\hit}\gamma^t c(x_t)$. This is the expected
reward under the successor measure when the goal atom carries reward $R$ and each pre-absorption state carries
$-c$, so rewards and costs share one unit. An estimator scores the candidate by
$\widehat W R-(1-\widehat W)\,\E_{x\sim\widehat M^{\mathrm{pre}}}[c(x)]$. In contrast, the hazard-avoidance rule
considers only pre-goal hazard exposure, ranking candidates solely by their discounted hazard-exposure fraction
under the estimated pre-absorption measure. The two single-signal baselines isolate one input: Reward-only ranks
candidates by $R$, while Reachability-only ranks them by ground-truth $W$; neither uses hazard exposure.

Each seed, discount, and rule draws $20{,}000$ decision instances. Optimal-set accuracy is the fraction of
choices attaining the maximum ground-truth decision score, allowing ties, averaged over $n=8$
estimator-training seeds. Appendix~\ref{supp:goalsel-contrast} also reports regret, the loss in true score
relative to the best candidate, which gives the same AAF-versus-direct-SM ordering.
Figure~\ref{supp:fig:goalsel} illustrates the decision structure with goals labelled by qualitative reward level.

\begin{figure*}[!t]
\centering
\includegraphics[width=0.99\textwidth]{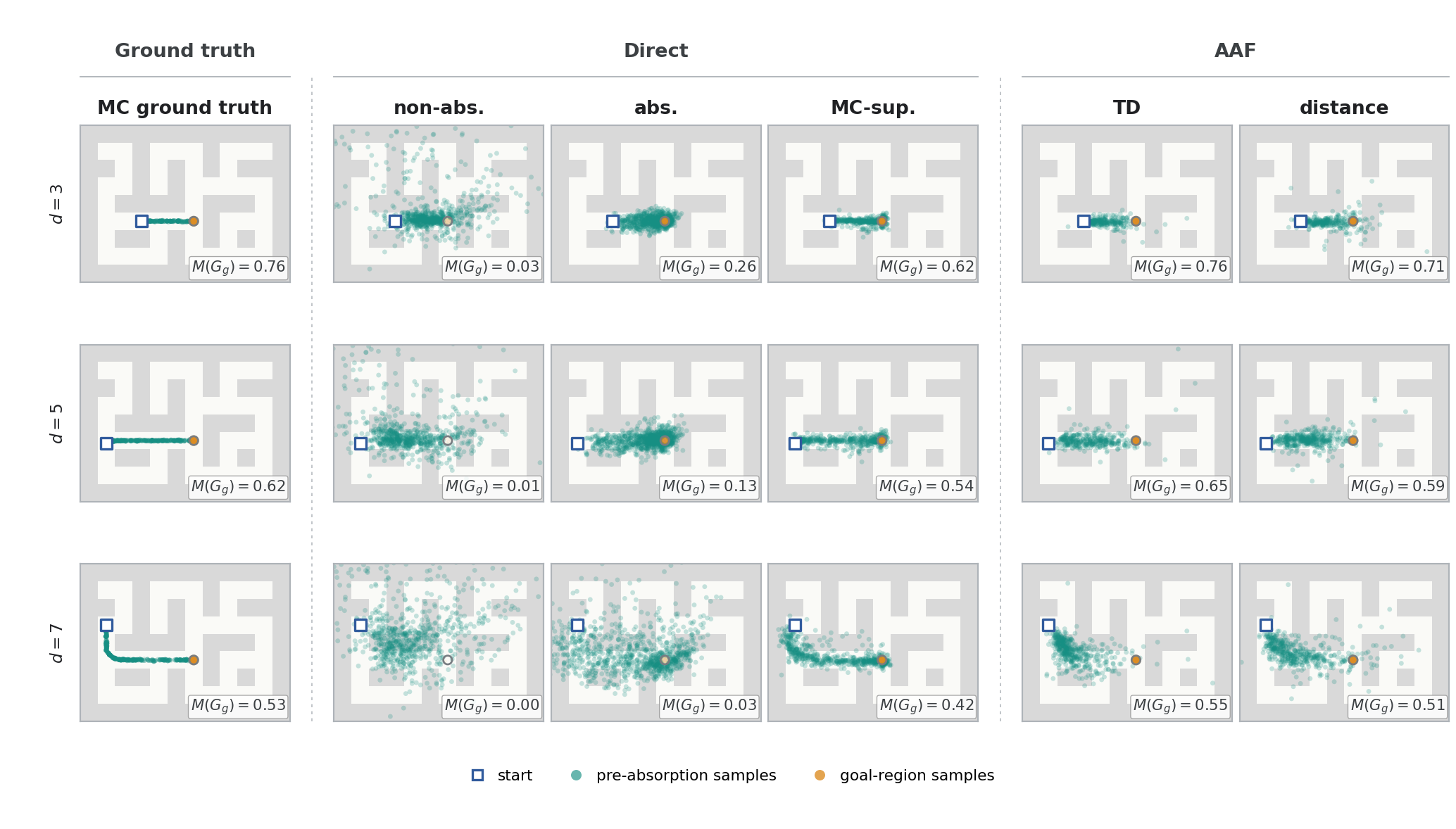}
\caption{Full-measure samples along a controlled nested-path slice at $\gamma=.995$. The goal and trained
estimators are fixed, while the start moves along the same path branch at geodesic distances $d=3,5,7$. Each panel
shows 1,000 equal-mass samples; teal denotes pre-absorption samples, orange denotes goal-region samples, and
$M(G_g)$ reports the displayed measure's mass inside the goal region. This is an illustrative slice rather
than an aggregate distance evaluation.}
\label{supp:fig:path-slice}
\end{figure*}

\subsection{Subgoal-Composition Protocol}
\label{supp:subgoal-protocol}

The composition experiment uses \texttt{pointmaze-large-navigate-v0} and the deterministic QRL policy used in
the PointMaze learned-policy study. AAF and the direct SM estimator with goal absorption are trained separately at
$\gamma\in\{.99,.995,.998\}$ from the same policy-shifted offline data and with the same per-model training budget
(Table~\ref{supp:tab:config}). Ground-truth rollouts for the direct, leg, and switched paths share $H=4000$ and the corresponding raised
environment time limit; the largest scored hitting time is $269$. For each seed,
we sample start and goal cells independently and uniformly from the non-wall cells, retaining pairs reached by
the deterministic QRL policy in at least six steps so that the subgoal lies on a nontrivial realized path.
For each retained pair $s\to g$, we supply an on-path
subgoal $w$ and compare the one-shot estimate with a two-leg
composition through $w$. The composition reuses the factorization one level up: leg~1 supplies its goal mass
$\Wabs(s,w)$ and its normalized pre-absorption measure, and leg~2 supplies the whole successor measure from
$w$,
\begin{equation}
  \begin{aligned}
  \widehat{\Mg}_{\mathrm{comp}}(s,g;w)
  &=\bigl(1-\widehat W(s,w)\bigr)\widehat{\Mpre}(s,w)\\
  &\quad+\widehat W(s,w)\,\widehat{\Mg}(w,g),
  \end{aligned}
  \label{supp:eq:compose}
\end{equation}
so the composed measure assigns goal-atom mass $\widehat W(s,w)\widehat W(w,g)$ and has unit total mass by construction. AAF
reads $\Wabs(s,w)$ from its scalar head; the direct SM estimator has no such head and uses the mass its leg-1
measure places inside the goal region at $w$, the same goal-region mass used for its goal-atom error elsewhere. When a
component the composition requires has no support, the composition is left undefined rather than renormalized.
Each seed retains $48$ pairs, sampling $50$--$55$ candidates to do so, and supplies three subgoal fractions
($0.25$, $0.5$, $0.75$) per pair. Within each experiment seed, we sort the occupied grid-cell identities, reserve every
third cell, and use the remaining systematic two-thirds split as the evaluation cells. An instance enters the
common evaluation set only when both $s$ and $w$ lie in that split. This rule is fixed before scoring and uses
neither estimator predictions nor errors; every retained instance is evaluated for every compared estimator.
Pooled across the eight experiment seeds, the evaluation sets contain $473$ geometry-selected instances; one far-band instance is censored
because its subgoal is never reached, yielding $472$ scored instances. For neither reported estimator was a
composition left undefined at any discount. With exact factors, Equation~\eqref{supp:eq:compose} is the successor measure of the
two-leg policy that targets $w$ until hitting it and $g$ thereafter; it is not an identity for an arbitrary
one-shot policy targeting $g$. Here the supplied on-path subgoal is a prediction aid: both estimates are
evaluated against the same one-shot $s\to g$ successor measure, rather than against different routes. The composed estimator therefore requires
twice the inference of the one-shot estimator. Concurrent work extends successor measures with a switching
construction for hierarchical zero-shot control, where the subgoal structure is learned rather than supplied
\citep{SWITCHSM}; here the subgoal is given and serves only as a prediction aid. Figure~\ref{supp:fig:subgoalsetup} shows the geometry: a
deterministic $s\to g$ trajectory, banded by travel time into near/mid/far, is split at the on-path subgoal
$w$ into two shorter legs whose successor measures are composed.

\FloatBarrier
\section{Additional Results}
\label{supp:app-results}

Throughout this section, we call a difference \emph{detectable} when its reported $95\%$ interval, adjusted for
multiplicity where stated, excludes zero and \emph{unresolved} when it contains zero.

\begin{figure*}[!t]
\centering
\includegraphics[width=0.97\textwidth]{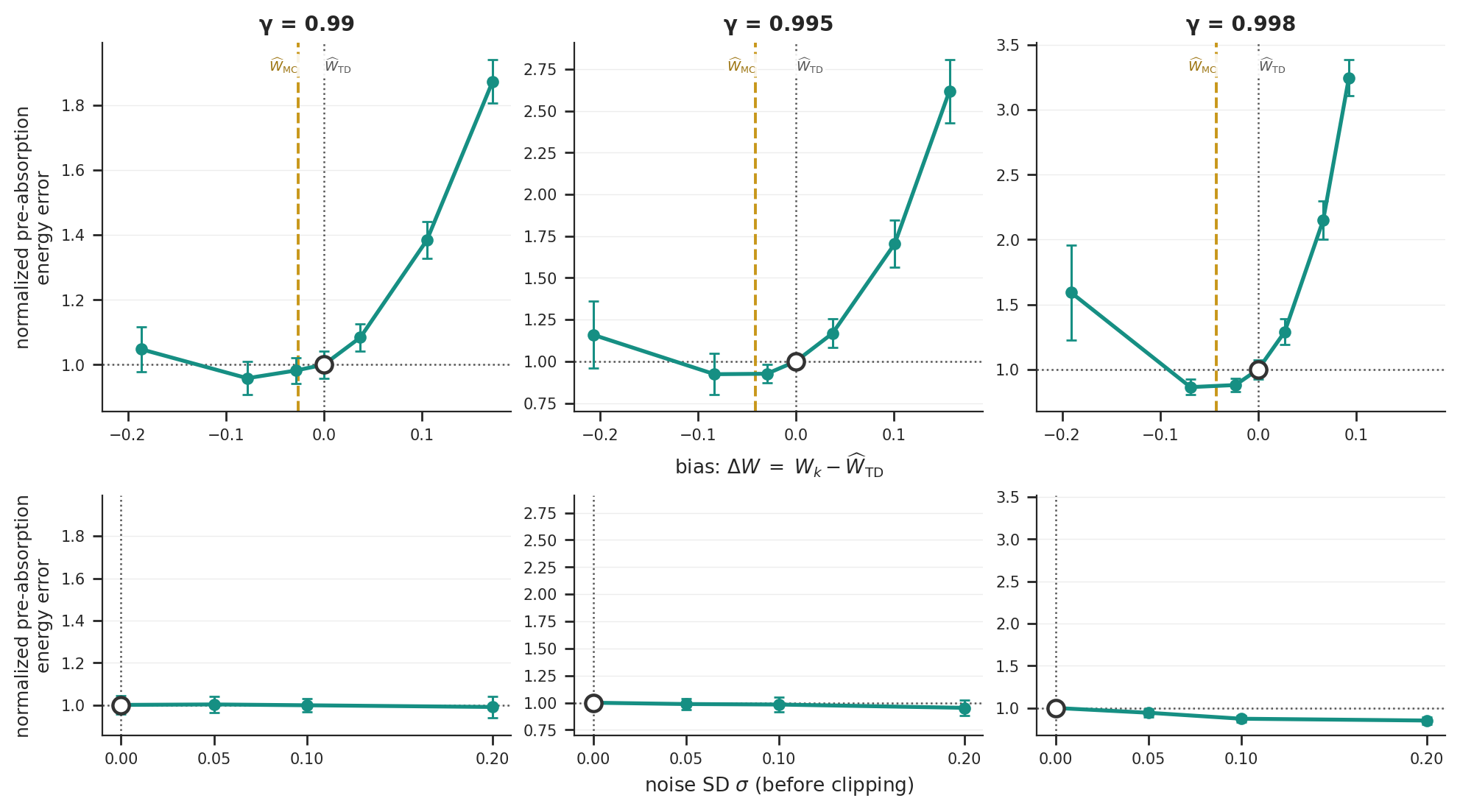}
\caption{Pre-absorption energy error when the goal-atom estimate in the survival mass is perturbed, normalized by
the unperturbed value. Top: systematic bias, against the mean induced shift
$\Delta W=W_k-\widehat W_{\mathrm{TD}}$ over the non-goal training transitions (state and next state outside the goal region); the dash marks the bias at which the mean
induced mass on the evaluation inputs matches the Monte-Carlo estimate. Bottom: clipped Gaussian noise with standard deviation $\sigma$
before clipping, normalized by a fresh retrain at $\sigma{=}0$ (post-hoc). Each column shares one vertical scale.
Only the survival-mass route changes the pre-absorption estimate; using the perturbed mass as the goal atom
leaves it unchanged. Points are mean errors over $n=6$ estimator-training seeds and bars their $95\%$
$t$-intervals, both divided by the reference mean; the bars are not paired contrasts, which Table~\ref{supp:tab:wnoise}
gives for noise.}
\label{supp:fig:wdose}
\end{figure*}

\subsection{Qualitative Comparison Along a Controlled Path Slice}
\label{supp:path-slice}

To complement the fixed-start discount comparison in Figure~3, we fix the goal and
$\gamma=.995$ and move the start along one nested PointMaze path at geodesic distances $d=3,5,7$. All rows
use the same trained estimators, oracle target policy, and OGBench mixed goal-sampling scheme.

Across the slice (Figure~\ref{supp:fig:path-slice}), both AAF variants track the Monte-Carlo goal-atom mass as it varies with the start, whereas
the absorbing direct SM estimator realizes a progressively smaller fraction of that mass. The MC-supervised
estimator produces visually concentrated route-aligned clouds but under-allocates goal mass at all three
displayed starts. This qualitative slice therefore illustrates that visually plausible spatial samples do not
by themselves establish accurate goal-atom mass.

\subsection{Sensitivity to the Goal-Atom Estimate}
\label{supp:wdose}

\begin{figure*}[!t]
\centering
\includegraphics[width=0.97\textwidth]{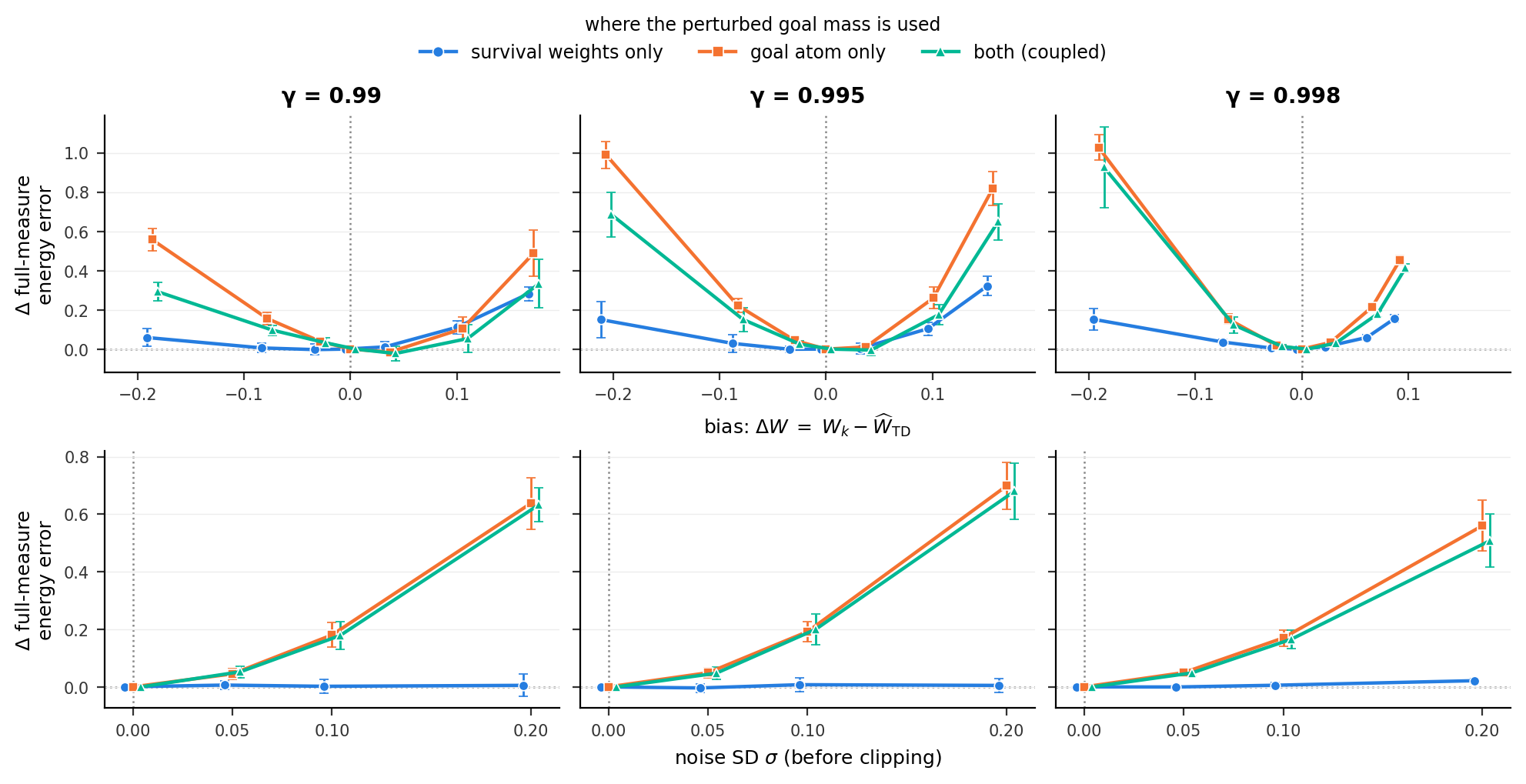}
\caption{Paired change in full-measure energy error when the perturbed goal-atom estimate is used in the survival
mass only, in the goal atom only, or in both (coupled). Top: systematic bias, against the mean shift $\Delta W$ of
Figure~\ref{supp:fig:wdose}; $\Delta W{=}0$ is the unperturbed estimator, and all three variants use the models of
that figure. Bottom: clipped Gaussian noise with standard deviation $\sigma$ before clipping, against a fresh
retrain at $\sigma{=}0$. Positive is worse. Points are means of paired per-seed differences over $n=6$
estimator-training seeds; bars are pointwise $95\%$ $t$-intervals without multiplicity correction. The reference
point is zero by construction, and markers are offset horizontally for legibility.}
\label{supp:fig:wsens}
\end{figure*}

AAF uses the scalar goal-atom estimate $\widehat W_{\mathrm{TD}}$ in two places: as the per-input survival mass
$1-\widehat W_{\mathrm{TD}}$ that weights the pre-absorption flow's continuation target
(Equation~\eqref{supp:eq:implementedflowloss}), and as the goal-atom mass in the final mixture
(Sec.~3). An error in $\widehat W_{\mathrm{TD}}$ can therefore reach the full measure through both components.
This section perturbs $\widehat W_{\mathrm{TD}}$ with systematic bias and with random noise, and examines first
the pre-absorption estimate (Figure~\ref{supp:fig:wdose}) and then the full measure
(Figure~\ref{supp:fig:wsens}). All experiments use the oracle-policy PointMaze-Large setting of Figure~2 with the mixed goal sampling above and $n=6$ estimator-training seeds. They retrain the estimators
under the same protocol rather than reuse Figure~2's models and average over a slightly different set of
evaluation instances, so their unperturbed errors differ from Figure~2(c) by up to $4\%$; every interval
below is a paired comparison within these runs unless stated otherwise.

\paragraph{Perturbations.}
Systematic bias retrains the flow under a one-parameter family that raises the survival mass to a power,
$m_k=(1-\widehat W_{\mathrm{TD}})^k$, so the induced goal mass $W_k=1-(1-\widehat W_{\mathrm{TD}})^k$ is shifted
monotonically below ($k<1$) or above ($k>1$) the value used in the main experiments; $k{=}1$ recovers the
estimator used everywhere else, and we use $k\in\{.5,.75,.9,1.15,1.5,2\}$. All bias variants share the same
training data, initialization, and minibatch stream, so they differ only in the survival-mass vector. Random
error adds clipped Gaussian noise, $W_\sigma=\operatorname{clip}(\widehat W_{\mathrm{TD}}+\sigma\varepsilon,0,1)$
with $\varepsilon\sim\mathcal N(0,1)$ drawn independently for each input and one realization per seed, and
$\sigma\in\{.05,.1,.2\}$ the standard deviation before clipping; the flow is retrained with $1-W_\sigma$ as the
survival mass, against a fresh retrain at $\sigma{=}0$ with the same seeds.

\paragraph{Pre-absorption estimate under bias.}
The pre-absorption estimate sees $\widehat W_{\mathrm{TD}}$ only through the survival mass. Under bias, we test
whether changing the survival-mass field specifically changes pre-absorption energy error, rather than acting
only through the total amount of mass removed. The response is U-shaped at every discount
(Figure~\ref{supp:fig:wdose}, top), with a shallow interior minimum to the left of the TD estimate
used in the main experiments---a slightly lowered goal mass---near the offset where the mean induced mass
matches the Monte-Carlo estimate. The right branch steepens with $\gamma$: at $k=2$, error reaches
$1.9\times$, $2.6\times$, and $3.2\times$ the $k=1$ value for $\gamma=.99,.995,.998$, respectively.
Absolute $k=1$ energies are $1.23$, $1.70$, and $2.52$. For $k$ between $.5$ and $1.5$, which moves the mean
induced mass by up to about $.2$ downward or $.1$ upward, pre-absorption error stays below that of the absorbing
direct SM estimator in Figure~2(c) in point estimates; this is a cross-experiment comparison, and at
$\gamma{=}.998$ and $k{=}1.5$ the two intervals overlap.

\paragraph{Interpreting the mean-mass marker and controls.}
$\Delta W$ is a marginal quantity, so $\widehat W_{\mathrm{MC}}$ locates where the
\emph{mean} induced mass matches truth, not where the per-input field is correct; the minimum lying near it is
therefore consistent with, but does not establish, an accurate per-input mass.
For a conditioning tuple $z$, write
$\bar m(z)=\E[m(z')\mid z]$. Because the $(1-\gamma)$ current-state leg carries a fixed weight, changing the
survival-mass field changes the normalized population continuation coefficient
$\gamma\bar m(z)/[(1-\gamma)+\gamma\bar m(z)]$ and reweights its next-state kernel through $m(z')$.
The branches are therefore not explained by a pure rescaling of the batch loss; a control that performs only
that rescaling leaves the estimate unchanged. A mean-matched control that holds the per-input pattern at
$k{=}1$ and changes only its magnitude reproduces a larger portion of the end-point change than the permuted
control. This indicates that the marginal level is the larger of the two measured effects in these controls.
Permuting the survival mass across inputs at a fixed marginal also increases error relative to $k{=}1$
($1.56\times$, $1.40\times$, $1.11\times$), indicating an additional contribution from per-input
correspondence. The difference between the two control effects is largest at $\gamma{=}.998$, where their
measured absolute changes differ by a factor of about thirty-five.

\begin{table*}[t]
\centering
\footnotesize
\caption{Pre-absorption energy error at the family's left endpoint (naive masking, $k{=}0$): absolute values,
their ratio to the reported $k{=}1$ estimator, and paired per-seed differences from it ($\downarrow$ is better,
so positive is worse). \emph{Permuted} holds the
marginal survival mass fixed and destroys only the per-input correspondence; \emph{mean-matched} holds the
per-input pattern and raises only its marginal level. Means with $95\%$ $t$-intervals over $n=6$
estimator-training seeds, written as mean\,$\pm$\,half-width.}
\label{supp:tab:wdose-endpoint}
\begin{tabular}{lcccccc}
\toprule
 & \multicolumn{3}{c}{absolute error} & \multicolumn{3}{c}{paired difference from $k{=}1$} \\
\cmidrule(lr){2-4}\cmidrule(lr){5-7}
$\gamma$ & $k{=}1$ & $k{=}0$ & ratio & $k{=}0$ & mean-matched & permuted \\
\midrule
.990 & $1.23\pm0.05$ & $2.29\pm0.36$ & $1.86\times$ & $+1.06\pm0.35$ & $+1.28\pm0.32$ & $+0.68\pm0.07$ \\
.995 & $1.70\pm0.07$ & $6.91\pm2.55$ & $4.06\times$ & $+5.21\pm2.55$ & $+2.96\pm1.53$ & $+0.67\pm0.08$ \\
.998 & $2.52\pm0.18$ & $22.2\pm7.9$  & $8.80\times$ & $+19.6\pm7.9$  & $+10.2\pm4.0$  & $+0.29\pm0.11$ \\
\bottomrule
\end{tabular}

\bigskip
\caption{Clipped Gaussian noise in the goal-atom estimate. The realized perturbation on the evaluation
instances is the root-mean-square change after clipping and the percentage of values clipped at $0$ and at $1$
(simple means over seeds). The paired changes are the full-measure energy error of the coupled variant (the
primary metric) and the pre-absorption energy error (post-hoc; the survival-only and coupled variants share the
same flow). Means with pointwise $95\%$ $t$-intervals over $n=6$ seeds; positive is worse.}
\label{supp:tab:wnoise}
\begin{tabular}{llcccc}
\toprule
 & & \multicolumn{2}{c}{realized perturbation} & \multicolumn{2}{c}{paired change in energy error} \\
\cmidrule(lr){3-4}\cmidrule(lr){5-6}
$\gamma$ & $\sigma$ & RMSE & clipped at $0/1$ (\%) & full measure, coupled & pre-absorption \\
\midrule
.99  & .05 & $0.051$ & $0.2/0.6$  & $+0.052$ $[+0.032,+0.073]$ & $+0.003$ $[-0.014,+0.020]$ \\
.99  & .10 & $0.099$ & $1.9/1.4$  & $+0.178$ $[+0.130,+0.226]$ & $-0.002$ $[-0.023,+0.019]$ \\
.99  & .20 & $0.188$ & $7.7/3.5$  & $+0.633$ $[+0.574,+0.692]$ & $-0.012$ $[-0.059,+0.035]$ \\
.995 & .05 & $0.050$ & $0.0/2.3$  & $+0.047$ $[+0.026,+0.068]$ & $-0.021$ $[-0.057,+0.015]$ \\
.995 & .10 & $0.098$ & $0.0/4.5$  & $+0.200$ $[+0.146,+0.254]$ & $-0.029$ $[-0.125,+0.068]$ \\
.995 & .20 & $0.185$ & $0.8/10.2$ & $+0.680$ $[+0.582,+0.779]$ & $-0.080$ $[-0.171,+0.011]$ \\
.998 & .05 & $0.047$ & $0.0/9.1$  & $+0.048$ $[+0.037,+0.060]$ & $-0.143$ $[-0.218,-0.068]$ \\
.998 & .10 & $0.088$ & $0.0/15.5$ & $+0.165$ $[+0.133,+0.198]$ & $-0.321$ $[-0.433,-0.208]$ \\
.998 & .20 & $0.160$ & $0.0/26.3$ & $+0.508$ $[+0.417,+0.600]$ & $-0.374$ $[-0.571,-0.178]$ \\
\bottomrule
\end{tabular}
\end{table*}

\paragraph{The left endpoint: removing the survival correction entirely.}
Setting $k{=}0$ makes $m\equiv1$ on every non-goal training transition, which is the ordinary killed bootstrap---the
survival correction removed rather than perturbed. We call this naive masking: the bootstrap stops at the goal, as
in a termination-aware TD target, but the continuation is not reweighted by the survival mass. It is the family's left endpoint and is reported here
rather than on the curve above, because its induced mass is $W_0=0$, placing $\Delta W=-\widehat
W_{\mathrm{TD}}$ far outside that panel's range. Pre-absorption error rises to $1.86\times$, $4.06\times$ and
$8.80\times$ the $k{=}1$ value (Table~\ref{supp:tab:wdose-endpoint}), the estimate over-disperses rather than
concentrating (the root-mean-square distance of its samples from their mean is $23.6$ against a Monte-Carlo $5.7$ at
$\gamma{=}.998$, where $k{=}1$ gives $6.2$),
and it becomes unstable across estimator-training seeds: at $\gamma{=}.998$ the six seeds split into two at
$12.6$ and four spanning $25.7$--$29.4$, while $k{=}1$ stays within $2.27$--$2.70$. The change under the
mean-matched control is similar to about half of the degradation at the two higher discounts and to the full
degradation at $\gamma{=}.99$, consistent with both measured channels contributing.
In point estimates, removing the correction eliminates AAF's pre-absorption advantage over the absorbing
direct estimator at $\gamma{=}.99$ and reverses it at $\gamma{=}.995$ and $.998$; its full-measure advantage
remains because this intervention leaves the separately supplied goal-atom mass unchanged. This is consistent
with the controlled comparison in the main text, where substituting the goal-atom estimate reduces much of
the full-measure gap. This cross-experiment comparison is descriptive: the direct-estimator result comes from the
matched main-paper experiment rather than from this sensitivity experiment; Figure~2(c) plots
these $k{=}0$ errors beside that experiment's estimators on this basis. Moreover, the magnitude at $\gamma{=}.998$ is imprecise---the interval
half-width is about two fifths of the point estimate---because of the seed instability just described.

\paragraph{Pre-absorption estimate under noise.}
Under noise we found no detectable increase (Figure~\ref{supp:fig:wdose}, bottom; Table~\ref{supp:tab:wnoise}):
the paired differences are unresolved at $\gamma{=}.99$ and $.995$ and negative at $\gamma{=}.998$. This contrast
is a post-hoc analysis of a metric recorded as a pre-declared auxiliary. Clipping also shifts the mean of the
perturbed mass, most at $\gamma{=}.998$, where up to a quarter of the perturbed values reach the upper bound; the
decrease there is therefore not a pure effect of variance, and we do not interpret it further.

\paragraph{Effect on the full measure.}
Full-measure energy error scores the mixture of the goal atom and the pre-absorption estimate, so it is the
metric that sees both routes. To separate them, we use each perturbed mass at three points: in the survival mass
only (the retrained flow above, with the unperturbed atom in the final mixture), in the goal atom only (the
unperturbed flow, with the perturbed mass replacing the atom), or in both (\emph{coupled}). For bias, all three
variants use the models of Figure~\ref{supp:fig:wdose}. Using a perturbed goal atom raises full-measure error in most settings (Figure~\ref{supp:fig:wsens}). Under
noise, the atom-only and coupled variants raise it at every tested $\sigma$ and discount, and the increase grows
with $\sigma$. Under bias, the coupled variant detectably raises it in 15 of the 18 combinations of $k$ and $\gamma$; the
remaining three, the smallest upward bias ($k{=}1.15$) at the two lower discounts and $k{=}1.5$ at
$\gamma{=}.99$, are unresolved.
The survival route alone matters less but is not inert: noise changed full-measure error detectably only at
$\gamma{=}.998$ and $\sigma{=}.2$, whereas the large biases ($k{=}.5$, $1.5$, $2$) raised it at every discount.
In point estimates the atom route produces the larger increase in 25 of the 27 settings, and the coupled change
is smaller than the atom-only change in every bias setting and in 7 of the 9 noise settings, so the effects of
the two routes do not add.

\paragraph{Coupling between the two components.}
These results describe how goal-atom estimation and pre-absorption learning interact. The survival correction
makes the pre-absorption target depend on $\widehat W_{\mathrm{TD}}$, and systematic bias in the survival mass
changes pre-absorption error, steeply when the goal-atom mass is overestimated at high discounts. For the moderate biases
tested, however, that error stays below the direct SM estimator's in point estimates, and random error up to
$\sigma{=}.2$ did not detectably increase it. In the final mixture, by contrast, the goal atom inherits the error
of $\widehat W_{\mathrm{TD}}$ directly, and that route produced the larger increase in full-measure error in
nearly all settings. In these tests, full-measure accuracy was therefore more sensitive to errors in the
goal-atom estimate through the goal atom than through the survival mass. The perturbations are synthetic and
come from one oracle-policy setting; we do not claim that the error of a learned $\widehat W_{\mathrm{TD}}$ falls
within the tested range, and we did not test joint or alternating training schedules for the two components.

\subsection{Estimator-Family Transfer: Flow versus Diffusion}
\label{supp:diffusion}

\begin{figure}[t]
\centering
\includegraphics[width=0.86\linewidth]{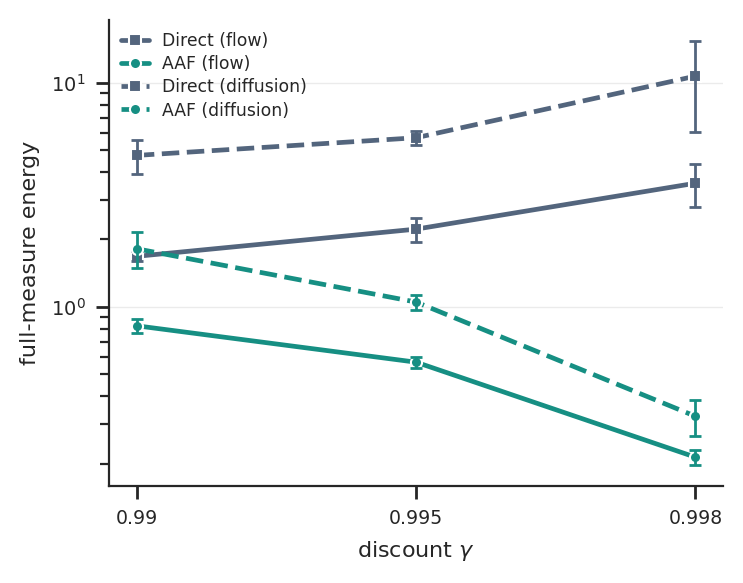}
\caption{Full-measure energy error on PointMaze under an oracle target policy, comparing the direct SM
estimator and AAF with conditional TD-flow (solid) or conditional TD-diffusion (dashed) as the pre-absorption
estimator. Colour identifies direct SM versus AAF and line style identifies the backbone. Points are means over
$n=6$ estimator-training seeds; bars are $95\%$ $t$-intervals.}
\label{supp:fig:diffusion}
\end{figure}

The factorization in the main text is agnostic to the generative model used for the normalized
pre-absorption measure (Sec.~3): it requires only some learner of a normalized measure target,
and flow matching is one instance. Our diffusion backbone adapts the coupled-noise, target-network temporal-difference
update of Bellman Diffusion Models~\citep{BELLMANDIFF} to an $x_0$-prediction DDIM: an EMA-generated successor
sample is re-noised with the same noise, and the online predictor is regressed to the EMA $x_0$ prediction.
Goal conditioning, goal absorption, and AAF's survival weighting are the adaptations made here. To corroborate
this empirically we repeat the matched comparison between
the direct SM estimator and AAF from
Figure~2 after replacing the conditional TD-flow estimator by a conditional
TD-diffusion estimator, holding the target policy (oracle), the mixed goal sampling,
evaluation instances, and seed budget ($n=6$) fixed. Only the pre-absorption measure estimator changes
(Figure~\ref{supp:fig:diffusion}).

Within each tested backbone, AAF is more accurate than the direct SM estimator at every discount, and the
advantage grows with $\gamma$. Thus the relative factorization benefit is reproduced with the tested diffusion
implementation rather than appearing only with flow matching. This is a within-backbone comparison: diffusion
has higher absolute error than matched flow, so the result does not establish estimator-family parity or an
unqualified model-agnostic claim.

\subsection{Paired Contrasts for the Reported Comparisons}
\label{supp:crossenv-contrast}

Figures~2 and~4 show each estimator's own interval. Table~\ref{supp:tab:crossenv-contrast} reports the
seed-matched contrast $\Delta=\mathrm{err}_{\mathrm{direct\,SM}}-\mathrm{err}_{\mathrm{AAF}}$ instead, formed
within a seed on the same evaluation set, since overlapping marginal intervals do not test a difference.
Positive favours AAF. The paired estimates favour AAF in every cell; the interval overlaps zero only for
pre-absorption energy on AntMaze at $\gamma=.995$. Table~\ref{supp:tab:ladder-contrast} reports the analogous
controlled-study contrasts, whose intervals are positive at every discount for all three metrics. The MC-supervised
comparator is omitted there because its variants use independent minibatch randomness, so its seeds are not
matched to the others. Intervals in both tables are reported per cell without a multiplicity adjustment and
are descriptive rather than simultaneous tests.
For PointMaze, absolute error is formed for each evaluation instance before pooling; instances that share a goal cell
are not averaged before applying the absolute loss.

\begin{table}[t]
\centering
\footnotesize
\caption{Controlled PointMaze study: seed-matched contrast
$\Delta=\mathrm{err}_{\mathrm{direct\,SM\,(abs.)}}-\mathrm{err}_{\mathrm{AAF (TD)}}$ ($\uparrow$ favours AAF),
with $95\%$ $t$-intervals over $n=6$ estimator-training seeds.}
\label{supp:tab:ladder-contrast}
\begin{tabular*}{\columnwidth}{@{\extracolsep{\fill}}lrrr@{}}
\toprule
$\gamma$ & Full energy & Goal-atom MAE & Pre-abs. energy \\
\midrule
$.990$ & $0.84\,[0.74,0.95]$ & $0.21\,[0.20,0.22]$ & $0.99\,[0.84,1.15]$ \\
$.995$ & $1.59\,[1.33,1.85]$ & $0.36\,[0.35,0.38]$ & $1.80\,[1.34,2.25]$ \\
$.998$ & $3.17\,[2.45,3.88]$ & $0.55\,[0.53,0.56]$ & $3.10\,[2.57,3.63]$ \\
\bottomrule
\end{tabular*}
\end{table}

\begin{table*}[t]
\centering
\scriptsize
\caption{Seed-matched contrast $\Delta=\mathrm{err}_{\mathrm{direct\,SM}}-\mathrm{err}_{\mathrm{AAF (TD)}}$
($\uparrow$ favours AAF), with $95\%$ $t$-intervals over $n=6$ estimator-training seeds. Full-measure energy
evaluates $(1-\widehat W)\widehat{\Mpre}+\widehat W\dgoal$.}
\label{supp:tab:crossenv-contrast}
\setlength{\tabcolsep}{3.5pt}
\begin{tabular}{llrrr}
\toprule
Task & $\gamma$ & Full-measure energy & Goal-atom MAE & Pre-absorption energy \\
\midrule
PointMaze-Large & $.990$ & $0.76\,[0.66,0.86]$ & $0.181\,[0.170,0.192]$ & $1.27\,[1.16,1.38]$ \\
                & $.995$ & $1.12\,[0.92,1.32]$ & $0.295\,[0.282,0.308]$ & $2.19\,[1.74,2.63]$ \\
                & $.998$ & $2.09\,[1.38,2.81]$ & $0.443\,[0.432,0.453]$ & $3.09\,[2.52,3.65]$ \\
\addlinespace[1.5pt]
PointMaze-Giant & $.990$ & $1.11\,[0.65,1.57]$ & $0.130\,[0.126,0.134]$ & $1.19\,[0.73,1.65]$ \\
                & $.995$ & $2.31\,[1.35,3.28]$ & $0.249\,[0.243,0.255]$ & $2.15\,[1.19,3.10]$ \\
                & $.998$ & $6.50\,[4.60,8.41]$ & $0.408\,[0.394,0.423]$ & $3.67\,[2.62,4.72]$ \\
\addlinespace[1.5pt]
AntMaze & $.990$ & $0.67\,[0.57,0.76]$ & $0.17\,[0.16,0.17]$ & $0.33\,[0.23,0.43]$ \\
        & $.995$ & $1.83\,[1.49,2.17]$ & $0.35\,[0.32,0.38]$ & $0.06\,[-0.39,0.51]$ \\
        & $.998$ & $6.52\,[5.20,7.85]$ & $0.48\,[0.45,0.50]$ & $1.71\,[0.40,3.03]$ \\
\addlinespace[1.5pt]
Cube & $.900$ & $0.0056\,[0.0009,0.0104]$ & $0.10\,[0.08,0.12]$ & $0.0035\,[0.0002,0.0068]$ \\
     & $.950$ & $0.095\,[0.067,0.122]$ & $0.35\,[0.34,0.36]$ & $0.08\,[0.06,0.11]$ \\
     & $.990$ & $2.18\,[1.93,2.43]$ & $0.71\,[0.69,0.73]$ & $2.07\,[1.83,2.30]$ \\
\bottomrule
\end{tabular}
\end{table*}

\subsection{Goal Selection: Paired Contrasts and Regret}
\label{supp:goalsel-contrast}

Table~\ref{supp:tab:goalsel-contrast} reports the paired contrast behind the main-paper goal-selection table,
$\Delta=\mathrm{acc}_{\mathrm{AAF}}-\mathrm{acc}_{\mathrm{direct\,SM}}$. Both accuracies are formed within a
seed on the same candidate sets, so the contrast is paired. The hazard maps are drawn per seed, so the
interval spans both estimator-training and hazard-map variation. The paired estimates are positive for both
decision rules at every discount. Their magnitude increases with $\gamma$ under reward-weighted selection,
where the decision depends on the goal-atom mass, and changes little under hazard avoidance, which uses only
the pre-absorption measure. These per-cell intervals are descriptive and are not adjusted for multiplicity.

\begin{table}[t]
\centering
\small
\caption{Paired contrast in optimal-set selection accuracy, $\Delta=\mathrm{acc}_{\mathrm{AAF}}-
\mathrm{acc}_{\mathrm{direct\,SM}}$, with $95\%$ $t$-intervals over $n=8$ estimator-training seeds.}
\label{supp:tab:goalsel-contrast}
\begin{tabular*}{\columnwidth}{@{\extracolsep{\fill}}lrr@{}}
\toprule
$\gamma$ & Reward-weighted & Hazard-avoidance \\
\midrule
.990 & $0.117\,[0.098,0.136]$ & $0.045\,[0.020,0.070]$ \\
.995 & $0.217\,[0.200,0.234]$ & $0.049\,[0.026,0.072]$ \\
.998 & $0.428\,[0.406,0.451]$ & $0.050\,[0.026,0.074]$ \\
\bottomrule
\end{tabular*}
\end{table}

\paragraph{Regret.}
Optimal-set accuracy records only whether a choice is optimal. Regret also records how much is lost: for one
decision, it is the true score of the best candidate minus the true score of the chosen candidate. Every rule is
scored with the same true score, which includes the hazard cost (Appendix~\ref{supp:goalsel}). For this analysis
the estimators were retrained with the same protocol, so the models differ from those behind
Table~1. Besides AAF, the direct SM estimator and Reward-only, we include
$\widehat W\times$reward, which multiplies AAF's own goal-atom estimate by the candidate reward and ignores the
hazard. It shows how much of AAF's decision comes from the goal-atom estimate alone.

\begin{table*}[t]
\centering
\footnotesize
\caption{Regret of the reward-weighted decision at the protocol's hazard cost, from estimators retrained with
the protocol of Table~1; lower is better. Means and paired contrasts over $n=8$
pairs of estimator-training seed and hazard-map set, with $95\%$ $t$-intervals. The interval marked $\dagger$ is
Bonferroni-adjusted over six contrasts fixed in advance (three discounts, two contrasts); the direct SM interval
is unadjusted and descriptive.}
\label{supp:tab:goalsel-regret}
\begin{tabular}{lcccccc}
\toprule
 & \multicolumn{4}{c}{Regret} & \multicolumn{2}{c}{Paired contrast with AAF} \\
\cmidrule(lr){2-5}\cmidrule(lr){6-7}
$\gamma$ & AAF & $\widehat W\times$reward & Direct SM & Reward-only & $\widehat W\times$reward$\,-\,$AAF &
Direct SM$\,-\,$AAF \\
\midrule
$.99$ & $0.037$ & $0.037$ & $0.060$ & $0.115$ & $+0.0007\,[-0.0003,+0.0016]^{\dagger}$ & $+0.023\,[+0.017,+0.029]$ \\
$.995$ & $0.054$ & $0.054$ & $0.113$ & $0.084$ & $+0.0002\,[-0.0013,+0.0017]^{\dagger}$ & $+0.060\,[+0.053,+0.066]$ \\
$.998$ & $0.072$ & $0.071$ & $0.208$ & $0.068$ & $-0.0009\,[-0.0023,+0.0005]^{\dagger}$ & $+0.136\,[+0.122,+0.150]$ \\
\bottomrule
\end{tabular}
\end{table*}

AAF's regret is lower than the direct SM estimator's at every discount, and the difference grows with $\gamma$
(Table~\ref{supp:tab:goalsel-regret}). Reward-only, which ignores goal mass, has higher regret than AAF at
$\gamma=.99$ and $.995$; at $\gamma=.998$ the difference is not resolved. At the protocol's hazard cost, the
regret of $\widehat W\times$reward could not be distinguished from AAF's at any discount. That cost is small
relative to the rewards, and the two rules chose different candidates in only $0.5$--$2.5\%$ of decisions.

\begin{figure*}[t]
\centering
\includegraphics[width=0.99\textwidth]{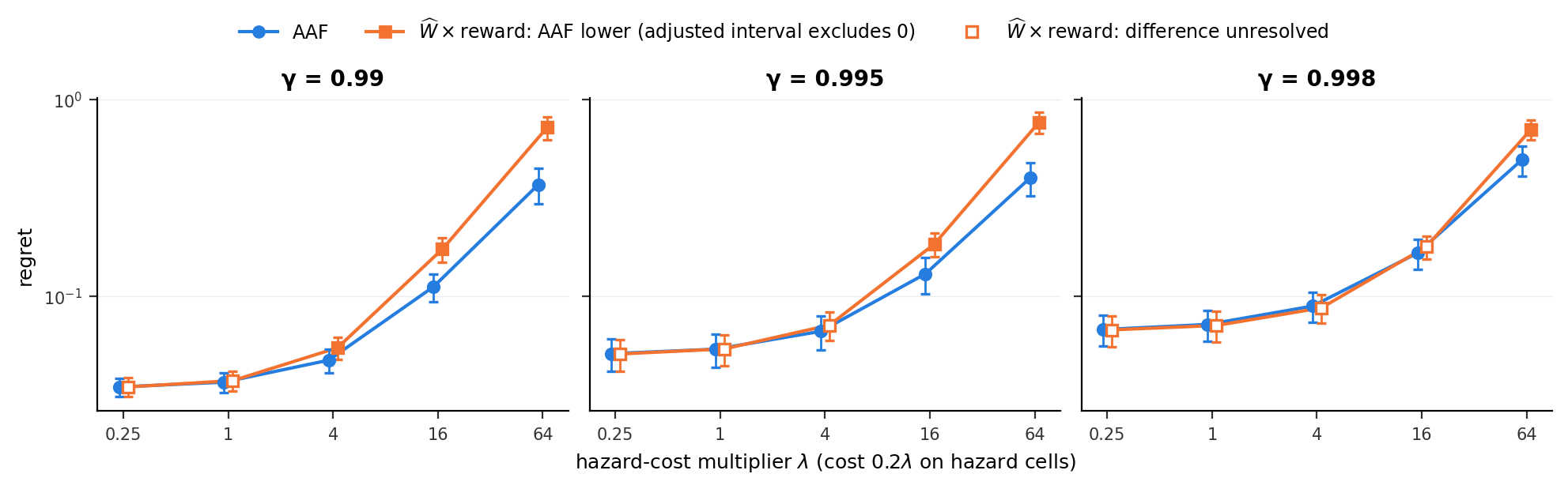}
\caption{Regret of the reward-weighted decision as the hazard cost is multiplied by $\lambda$, for AAF and
$\widehat W\times$reward (log scales, so the vertical gap reflects the ratio of the two regrets). The models,
rollouts and decisions are those of Table~\ref{supp:tab:goalsel-regret}, re-scored without retraining;
$\lambda=1$ reproduces its means. Bars are unadjusted $95\%$ $t$-intervals over $n=8$ pairs. A filled square marks
a setting where the paired difference $\widehat W\times$reward$\,-\,$AAF has a Bonferroni-adjusted interval
(over $30$ contrasts: five $\lambda$, three discounts, two contrasts) above zero; a hollow square, one where it
contains zero.}
\label{supp:fig:hazard-sweep}
\end{figure*}

\paragraph{Hazard-cost stress test.}
To see when the pre-absorption estimate matters, we re-scored the same models, rollouts and decisions with the
hazard cost multiplied by $\lambda\in\{0.25,1,4,16,64\}$, without retraining
(Figure~\ref{supp:fig:hazard-sweep}). AAF had detectably lower regret than
$\widehat W\times$reward in six of the fifteen settings: from $\lambda=4$ at $\gamma=.99$, from $\lambda=16$ at
$\gamma=.995$, and at $\lambda=64$ at $\gamma=.998$. The difference was not resolved in the other nine, and no
setting showed detectably lower regret for $\widehat W\times$reward. These comparisons use the true hazard map with AAF's
estimated pre-absorption measure; we did not test a separately learned hazard-cost estimator.

\subsection{Subgoal Composition: Additional Results}
\label{supp:subgoal}

For each estimator, let $E_{\mathrm{one}}$ be the full-measure energy distance between its one-shot
estimate $\widehat M(s,g)$ and the direct $s\to g$ target, and let $E_{\mathrm{comp}}$ be the corresponding
distance between its composed estimate $\widehat M_{\mathrm{comp}}(s,g;w)$ and that same target. We define the
composition gain as $B=E_{\mathrm{one}}-E_{\mathrm{comp}}$, so positive values mean that composition helps.

\begin{table}[!t]
\centering
\footnotesize
\caption{Composition gain $B=E_{\mathrm{one}}-E_{\mathrm{comp}}$ in full-measure energy, and its paired
contrast $\Delta=B_{\mathrm{AAF}}-B_{\mathrm{direct\,SM}}$. The $B$ column lists AAF/Direct SM; positive
values mean composition helps. Contrast intervals are $95\%$ $t$-intervals over $n=8$ seeds, paired on the
same evaluation pairs.}
\label{supp:tab:compose}
\label{supp:tab:compose-contrast}
\setlength{\tabcolsep}{2pt}
\begin{tabular*}{\columnwidth}{@{\extracolsep{\fill}}llrr@{}}
\toprule
$\gamma$ & Dist. & $B$ (AAF / Direct) & $\Delta$ [95\% CI] \\
\midrule
$.990$ & Near & $-0.04/0.14$ & $-0.18\,[-0.27,-0.09]$ \\
       & Mid  & $0.16/{-0.30}$ & $0.46\,[0.29,0.64]$ \\
       & Far  & $0.52/{-0.21}$ & $0.72\,[0.37,1.08]$ \\
\addlinespace[1.5pt]
$.995$ & Near & $0.00/0.16$ & $-0.16\,[-0.28,-0.03]$ \\
       & Mid  & $0.07/{-0.88}$ & $0.95\,[0.71,1.19]$ \\
       & Far  & $0.63/{-1.88}$ & $2.51\,[1.71,3.31]$ \\
\addlinespace[1.5pt]
$.998$ & Near & $0.00/0.13$ & $-0.13\,[-0.19,-0.07]$ \\
       & Mid  & $0.03/{-1.28}$ & $1.31\,[0.78,1.83]$ \\
       & Far  & $0.18/{-2.54}$ & $2.72\,[-0.80,6.23]$ \\
\bottomrule
\end{tabular*}
\end{table}

Table~\ref{supp:tab:compose} also reports the paired contrast
$\Delta=B_{\mathrm{AAF}}-B_{\mathrm{direct\,SM}}$. The main distance-dependent pattern is stable across the
three separately trained discount settings:
AAF composition helps at far distances, while composition with the direct SM estimator generally accumulates
error at mid and far distances. The experiment uses $n=8$ paired experiment seeds, each jointly determining estimator
training and its fixed evaluation set, and is a characterization rather than a powered confirmatory comparison.

The mid-distance contrasts are positive at all three discounts, as are the far-distance contrasts at
$\gamma=.99$ and $.995$. The far-distance interval at $\gamma=.998$ is wide in both directions, so we do not
read a discount trend from that cell. The near-distance contrasts are negative, where composition is a small
net cost for AAF and a small net gain for the direct SM estimator. These per-cell intervals are descriptive
and are not adjusted for multiplicity.

The absolute composed-energy difference $E_{\mathrm{direct\,SM}}-E_{\mathrm{AAF}}$ is positive in every displayed
cell and grows from $0.42/0.66/0.71$ in the near band to $1.48/4.06/9.34$ in the far band for
$\gamma=.99/.995/.998$. Separating full-measure and normalized pre-absorption errors shows that most of this gap is
in goal-atom mass: at $\gamma=.998$ in the far band, the full-energy gap is $9.34$, whereas the pre-absorption gap
is $0.41$.

As validity checks, the full-measure energy distance between the unsplit target trajectory and the trajectory
obtained by switching from $s\to w$ to $w\to g$ is $0.003$--$0.068$. The exact-factor composition error, obtained by
composing the exact leg successor measures with their exact goal masses, is $0.003$--$0.066$. These small values show
that the supplied on-path subgoal leaves the target successor measure nearly unchanged and that the composition
itself contributes little error. The result does not cover learned or off-path subgoals, stochastic execution,
longer chains, or equal-compute one-shot baselines.

\subsection{Terminal-Masked Density-Ratio and Classifier Baselines}
\label{supp:masked}

An estimator of the unnormalized successor measure can account for goal absorption without a separate goal-atom
model: it stops its bootstrap when the next state enters the goal region (terminal masking) and reads the
goal-atom mass as the mass that is missing. This section compares AAF with two estimators of this kind, a
squared-TD density-ratio estimator in the style of \citet{BLIER} and a classifier-TD estimator in the style of
C-Learning~\citep{CLEARNING}.

\begin{table*}[t]
\centering
\footnotesize
\caption{Terminal-masked baselines on learned-policy PointMaze-Large: means over $n=6$ seeds (lower is better for the
three errors). ``Mass $>1$'' is the percentage of evaluation instances whose estimated total pre-absorption mass
exceeds $1$ before projection; AAF's goal-atom head and the direct SM estimator's induced goal mass lie in $[0,1]$
by construction. Goal-atom MAE and the energies are computed after projection.}
\label{supp:tab:masked}
\begin{tabular}{llrrrr}
\toprule
$\gamma$ & Estimator & Mass $>1$ (\%) & Goal-atom MAE & Pre-absorption energy & Full-measure energy \\
\midrule
$.99$ & AAF (TD) & -- & $0.086$ & $1.244$ & $1.178$ \\
 & Direct SM & -- & $0.267$ & $2.477$ & $1.638$ \\
 & Squared-TD density ratio & $38.3$ & $0.194$ & $1.279$ & $1.638$ \\
 & Classifier TD (controlled) & $47.9$ & $0.247$ & $2.109$ & $2.965$ \\
 & Classifier TD (official critic) & $0.0$ & $0.519$ & $3.579$ & $7.493$ \\
\addlinespace[1.5pt]
$.995$ & AAF (TD) & -- & $0.132$ & $1.860$ & $1.704$ \\
 & Direct SM & -- & $0.426$ & $4.011$ & $2.501$ \\
 & Squared-TD density ratio & $11.3$ & $0.214$ & $1.724$ & $2.043$ \\
 & Classifier TD (controlled) & $25.8$ & $0.259$ & $2.148$ & $3.102$ \\
 & Classifier TD (official critic) & $0.0$ & $0.361$ & $3.528$ & $4.415$ \\
\addlinespace[1.5pt]
$.998$ & AAF (TD) & -- & $0.144$ & $3.086$ & $2.308$ \\
 & Direct SM & -- & $0.587$ & $6.230$ & $4.280$ \\
 & Squared-TD density ratio & $3.8$ & $0.244$ & $3.351$ & $2.576$ \\
 & Classifier TD (controlled) & $5.7$ & $0.203$ & $2.510$ & $2.840$ \\
 & Classifier TD (official critic) & $0.0$ & $0.157$ & $2.968$ & $2.553$ \\
\bottomrule
\end{tabular}
\end{table*}

\begin{table*}[t]
\centering
\footnotesize
\caption{Paired contrast with AAF on the same seeds and evaluation instances, $\Delta=\mathrm{err}_{\mathrm{baseline}}
-\mathrm{err}_{\mathrm{AAF (TD)}}$ ($\uparrow$ favours AAF), with $95\%$ $t$-intervals over $n=6$ seeds.
Intervals marked $\dagger$ are Bonferroni-adjusted over the six contrasts in goal-atom MAE and pre-absorption
energy that were fixed in advance for that estimator; the others are unadjusted and descriptive.}
\label{supp:tab:masked-contrast}
\begin{tabular}{lcccc}
\toprule
Estimator & $\gamma$ & Goal-atom MAE & Pre-absorption energy & Full-measure energy \\
\midrule
Squared-TD density ratio & $.99$ & $+0.108\,[+0.055,+0.162]^{\dagger}$ & $+0.035\,[-0.444,+0.515]^{\dagger}$ & $+0.460\,[+0.209,+0.710]$ \\
 & $.995$ & $+0.082\,[+0.048,+0.116]^{\dagger}$ & $-0.136\,[-0.574,+0.302]^{\dagger}$ & $+0.340\,[+0.113,+0.566]$ \\
 & $.998$ & $+0.099\,[-0.057,+0.255]^{\dagger}$ & $+0.265\,[-1.607,+2.138]^{\dagger}$ & $+0.267\,[-0.467,+1.001]$ \\
\addlinespace[1.5pt]
Classifier TD (controlled) & $.99$ & $+0.162\,[+0.132,+0.191]^{\dagger}$ & $+0.865\,[+0.374,+1.356]^{\dagger}$ & $+1.786\,[+1.483,+2.089]$ \\
 & $.995$ & $+0.127\,[+0.070,+0.184]^{\dagger}$ & $+0.288\,[-0.216,+0.792]^{\dagger}$ & $+1.399\,[+1.110,+1.687]$ \\
 & $.998$ & $+0.059\,[+0.019,+0.098]^{\dagger}$ & $-0.576\,[-1.472,+0.320]^{\dagger}$ & $+0.531\,[+0.200,+0.862]$ \\
\addlinespace[1.5pt]
Classifier TD (official critic) & $.99$ & $+0.433\,[+0.412,+0.454]$ & $+2.335\,[+2.035,+2.635]$ & $+6.315\,[+5.829,+6.801]$ \\
 & $.995$ & $+0.229\,[+0.206,+0.252]$ & $+1.668\,[+1.036,+2.300]$ & $+2.712\,[+2.401,+3.023]$ \\
 & $.998$ & $+0.013\,[-0.010,+0.035]$ & $-0.118\,[-0.356,+0.120]$ & $+0.244\,[+0.023,+0.466]$ \\
\bottomrule
\end{tabular}
\end{table*}

\paragraph{Estimators.}
For an input $z$ whose state is outside the goal region, both estimators represent the killed successor
submeasure $(1-\Wabs)\Mpre$ as an atom of mass $1-\gamma$ at the current state plus a learned continuation
density $v(z,\cdot)$ with respect to the empirical distribution $\rho$ of training states. The density is zero
inside the goal region, and its TD target bootstraps only when the next state is outside it. The total
pre-absorption mass is therefore $q=(1-\gamma)+c$ with continuation mass $c=\E_{x\sim\rho}[v(z,x)]$. The goal-atom estimate is
$\widehat W=1-q$, and the pre-absorption estimate is the submeasure divided by $q$. The density estimator
minimizes a squared TD loss on $v$. The classifier estimator minimizes a logistic TD loss whose optimal odds equal
$v$ when the network is unconstrained. Neither objective constrains $q$ to be at most $1$. When $q>1$ we keep the
current-state mass and scale the continuation mass down to $\gamma$, so that $q=1$ and $\widehat W=0$; we call
this projection.

We report two classifier variants. The controlled variant is our implementation and differs from the density estimator only in the loss and the
learning rate: it keeps the density estimator's network (three $256$-unit layers with GELU and LayerNorm), output parameterization,
initialization and minibatches, and replaces the squared TD loss by the classifier loss. Its learning rate is
$10^{-4}$ rather than the density estimator's $3\times10^{-4}$, because the larger value did not recover the exact
solution in a small tabular check. The official-critic variant
checks how far the comparison depends on implementation choices: it adapts the critic of the official C-Learning
implementation (its network, loss, optimizer and target clipping) to the fixed target policy and the
terminal-masked TD target. It trains only the critic on our data and does not reproduce the published C-Learning
agent, which also learns a policy.

\paragraph{Setting.}
All estimators use the learned-policy PointMaze-Large setting of Figure~4: the deterministic QRL
target policy, $40$k training transitions with the same goal mixture, $180$ evaluation instances and their
ground truth built by the same protocol, including its treatment of non-hitting rollouts
(Appendix~\ref{supp:experimental-settings}), $30$k updates per network, and $n=6$ estimator-training
seeds. AAF and the direct SM estimator are retrained with the submitted recipe, and all five estimators are scored
together with $40$ samples per estimated measure. Full-measure energy is therefore computed from samples of the
estimated mixture, not from a weighted point measure with an exact atom, and the values here should not be
compared with Figure~4 or Table~\ref{supp:tab:crossenv-contrast}.

\paragraph{Results.}
Without a mass constraint, the density and controlled classifier estimators often place more than unit mass on an
evaluation instance, most often at the lowest discount, whereas the official critic never does
(Table~\ref{supp:tab:masked}). After projection, the masked estimators' goal-atom MAE is higher than AAF's in every setting,
detectably in seven of the nine, and their full-measure energy is higher than AAF's on average at every discount
(Table~\ref{supp:tab:masked-contrast}). Pre-absorption energy separates the estimators less clearly: both
classifier variants are worse at $\gamma=.99$ and the official critic also at $.995$, while the remaining
differences, including all of the density estimator's, are not resolved.

In this experiment, terminal masking alone did not match AAF: in most settings the goal mass that the masked
estimators leave missing was a less accurate goal-atom estimate than AAF's separately trained head. The
pre-absorption results do not establish a consistent advantage across estimators and discounts. The results
concern one fixed target policy and evaluation set.

\end{document}